\documentclass[11pt]{article}
\usepackage[letterpaper,margin=1in]{geometry}
\usepackage[T1]{fontenc}
\usepackage{mathpazo}
\usepackage{microtype}
\usepackage{amsmath,amssymb,booktabs,tabularx,longtable,array,calc,iftex,xcolor,graphicx,flafter,placeins}
\usepackage{amsthm}
\theoremstyle{definition}
\newtheorem{definition}{Definition}
\theoremstyle{plain}
\newtheorem{proposition}{Proposition}
\newcolumntype{Y}{>{\raggedright\arraybackslash}X}
\newcolumntype{L}[1]{>{\raggedright\arraybackslash}p{#1}}
\newcommand{\tabletype}{\fontsize{8pt}{9.8pt}\selectfont\renewcommand{\arraystretch}{1.12}}

\usepackage[round,authoryear]{natbib}
\usepackage[hidelinks]{hyperref}
\newcommand{\BioCLTitleMain}{When Can One Medical Term Stand for Another?}
\newcommand{\BioCLSubtitle}{Sense and Substitution in a Language Model Audit of \texorpdfstring{WHO--MeSH}{WHO-MeSH} Pairs}
\newcommand{\BioCLTitle}{\BioCLTitleMain\ \BioCLSubtitle}

\def\ArtifactRepoURL{https://github.com/rachael1216/BioCL}
\def\ArtifactURL{https://github.com/rachael1216/BioCL/tree/4aa5207c161d5ecff8d8e940079bb33c7f8e22a2/reproducibility}
\usepackage{CJKutf8}
\DeclareRobustCommand{\zh}[1]{\begin{CJK*}{UTF8}{gbsn}#1\end{CJK*}}

\newcommand{\BioCLAuthorNames}{Ruiqi Liu, Yanlan Kang, and William Cheng-Chung Chu}
\newcommand{\BioCLByline}{%
  Ruiqi Liu\textsuperscript{1,2,3},\enspace
  Yanlan Kang\textsuperscript{1,2,*},\enspace
  William Cheng-Chung Chu\textsuperscript{1,*}}
\newcommand{\BioCLFuyaoName}{School of Computing and Artificial Intelligence,
  Fuyao University of Science and Technology}
\newcommand{\BioCLFuyaoAddress}{Fuzhou, Fujian 350109, China}
\newcommand{\BioCLIMPFName}{Institute for Medical Philosophy and Future
  Artificial Intelligence}
\newcommand{\BioCLIMPFAddress}{Rare Earth High-Tech Industrial Development
  Zone, Baotou 014010, Inner Mongolia, China}
\newcommand{\BioCLFudan}{Shanghai Medical College, Fudan University,
  138 Yi Xue Yuan Road, Xuhui District, Shanghai 200032, China}
\newcommand{\BioCLKangEmail}{\href{mailto:21110860035@m.fudan.edu.cn}{21110860035@m.fudan.edu.cn}}
\newcommand{\BioCLChuEmail}{\href{mailto:20240831@fyust.edu.cn}{20240831@fyust.edu.cn}}

\hypersetup{pdftitle={\BioCLTitle},pdfauthor={\BioCLAuthorNames}}
\newcommand{\appendixsection}[1]{\section{#1}}
\AddToHook{cmd/appendix/after}{%
  \counterwithin{table}{section}%
  \counterwithin{figure}{section}%
  \counterwithin{equation}{section}%
}

\title{%
  \begin{minipage}[t]{\textwidth}
    \centering
    \hrule height .85pt
    \vspace{9pt}
    \raisebox{-.5\height}{\includegraphics[height=24pt,trim=19bp 19bp 16bp 16bp,clip]{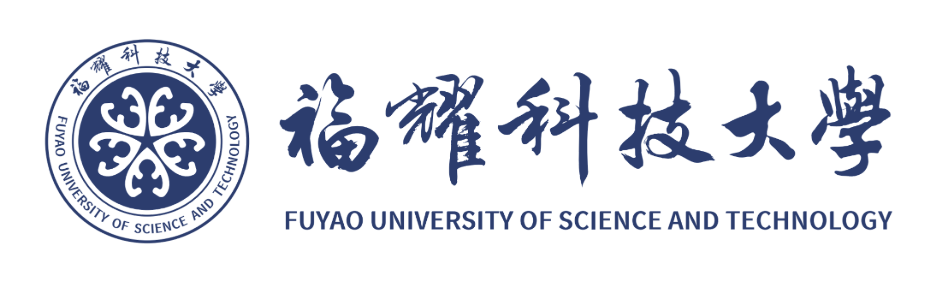}}%
    \hspace{14pt}%
    \raisebox{-.5\height}{\includegraphics[height=19pt]{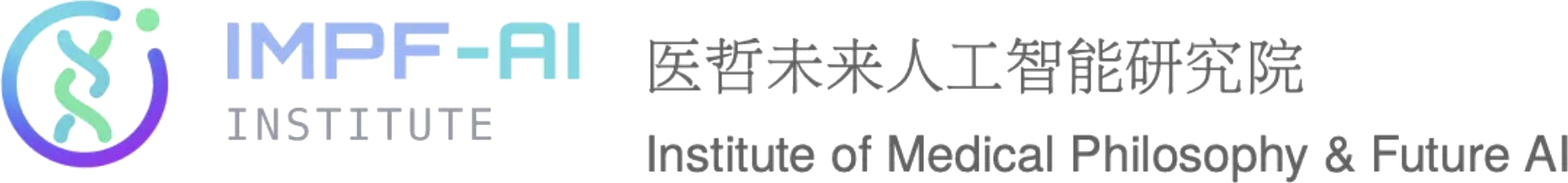}}%
    \hspace{14pt}%
    \raisebox{-.5\height}{\includegraphics[height=26pt]{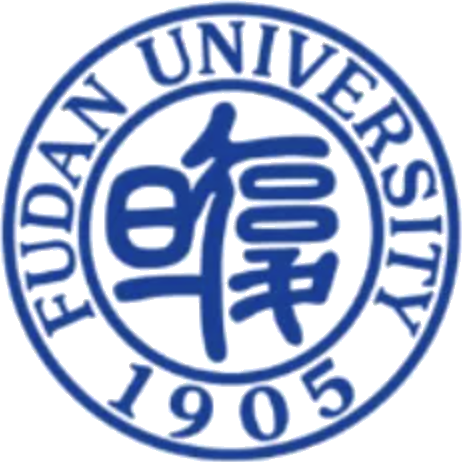}}\par
    \vspace{9pt}
    {\LARGE\bfseries \BioCLTitleMain\par}
    \vspace{3pt}
    {\large \BioCLSubtitle\par}
    \vspace{9pt}
    \hrule height .35pt
  \end{minipage}%
}
\newcommand{\BioCLArxivAuthorBlock}{%
  \parbox{\dimexpr\textwidth-2\tabcolsep\relax}{%
    \centering
    {\normalsize\bfseries \BioCLByline\par}
    \vspace{.65em}
    {\footnotesize
      \textsuperscript{1}\,\BioCLFuyaoName\par
      \BioCLFuyaoAddress\par
      \vspace{.2em}
      \textsuperscript{2}\,\BioCLIMPFName\par
      \BioCLIMPFAddress\par
      \vspace{.2em}
      \textsuperscript{3}\,\BioCLFudan\par
      \vspace{.4em}
      \textsuperscript{*}\,Corresponding authors\par
      Yanlan Kang (\BioCLKangEmail)\quad William Cheng-Chung Chu (\BioCLChuEmail)\par
      \vspace{.35em}
      \href{\ArtifactRepoURL}{%
        \raisebox{-0.17ex}{\includegraphics[height=1.45ex]{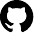}}%
        \hspace{0.35em}\texttt{github.com/rachael1216/BioCL}}\par
    }
  }%
}
\author{\BioCLArxivAuthorBlock}
\date{}

\begin{document}
\maketitle
\begin{abstract}
Whether one medical term can stand for another depends on the reading a passage supports. We formalize substitution on a specified reading, distinguish ontological collapse (conflating referents) from qualification erasure (dropping source conditions), and show how one exact link expands reachability in a terminology graph. We audit seven language-model checkpoints on links between the World Health Organization's traditional Chinese medicine terminology and Medical Subject Headings (MeSH). Of 117 held-out pairs across 41 concept families, 18 carry labels agreed on by two authors and 99 retain rule-derived labels. Exact name or alias matching recovers all 41 reference-positive pairs in the cross-lingual protocol and 40 in English, with no reference-negative matches in either. Yet rankings remain sensitive to wording. With source input and backend fixed, switching only the candidate sentence frame from Chinese to English raises Mistral-7B-Instruct's ROC AUC from 51.7\% to 70.1\%, while a linear readout of the shared pre-candidate states remains at 82.5\%. At development-fitted Youden cutoffs in the original protocol, false acceptance exceeds false rejection at all seven checkpoints, with four pointwise 95\% family-bootstrap intervals for the difference excluding zero. Even a stricter cutoff for Qwen2.5-14B Base admits a substitution that narrows allergic rhinitis to its seasonal subtype. Editors should record the intended sense and the passage that licenses each substitution.

\end{abstract}

\section{Introduction}
\label{introduction}

\begin{figure}[!htbp]
\centering
\includegraphics[width=0.94\linewidth]{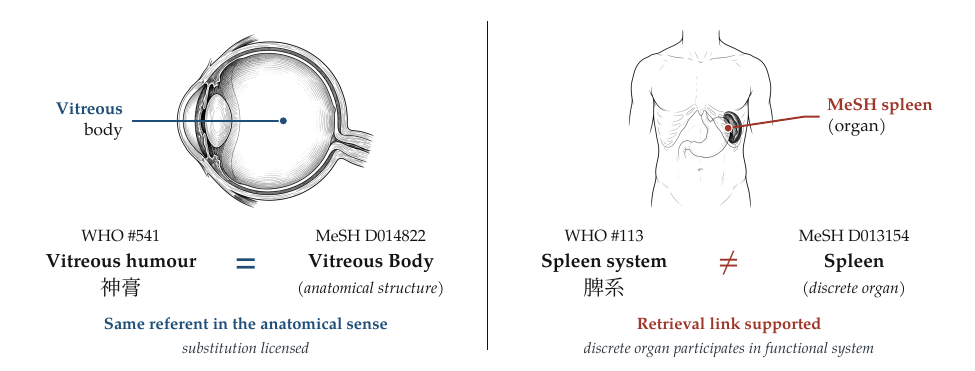}
\caption{Substitution and retrieval in two development pairs. Left, WHO entry~541 (\zh{神膏}, \emph{Vitreous humour}) and MeSH descriptor D014822 (\emph{Vitreous Body}) denote the gel between the lens and the retina; substitution is licensed in this anatomical sense. Right, WHO entry~113 (\zh{脾系}, \emph{Spleen system}) describes a functional system, whereas MeSH descriptor D013154 (\emph{Spleen}) denotes an organ that participates in that system; a cross-reference can guide a reader to the related entry, but substituting the terms would change the subject of the statement.}
\label{fig:study-teaser}
\end{figure}

Can a translator render \zh{脾系} (\emph{p\'{\i} x\`{\i}}) as \emph{Spleen}? Entry~113 in the World Health Organization (WHO) standard terminology for traditional Chinese medicine describes a functional system that includes the spleen, stomach, and other constituents. The Medical Subject Headings (MeSH) descriptor \emph{Spleen} designates an anatomical organ. An indexer might link the entries so that a search for the organ also finds the account of the system. A translator who replaced the system with the organ in that account would change the subject of the sentence. A second pair permits substitution in its anatomical sense: WHO entry~541 (\zh{神膏}, \emph{Vitreous humour}) and MeSH \emph{Vitreous Body} describe the gel between the lens and retina. We constructed both pairs from the cited records and use them as development examples in Figure~\ref{fig:study-teaser} \citep{who2022,mesh}.

Even identical headings can leave a translator with a decision. WHO entry~539 and MeSH D011680 both have the English heading \emph{Pupil}. The WHO entry describes a narrow sense referring to the opening in the iris and a broad sense that also includes attached tissues. The MeSH entry describes the opening. A passage that selects the narrow sense supports the substitution. The documented broad sense supplies a counterexample to approval across the whole WHO entry. A question asking whether the terms refer to ``the same object'' in a generic medical context leaves the intended reading open. On such a pair, agreement with a record-level reference label and a defensible interpretation of the sentence can come apart.

This distinction matters when a language model scores candidate mappings for editorial review. An editor sees the proposed link and may have access to both definitions. A later reader may see only the approved target term. Following \citet{blodgett-etal-2020-language}, we locate the ethical question in the particular inference licensed by that decision and in who will be able to inspect it. For example, a translator may assume that a seasonal qualifier introduced during mapping came from the original terminology.

\begin{figure}[!tp]
\centering
\includegraphics[width=\linewidth]{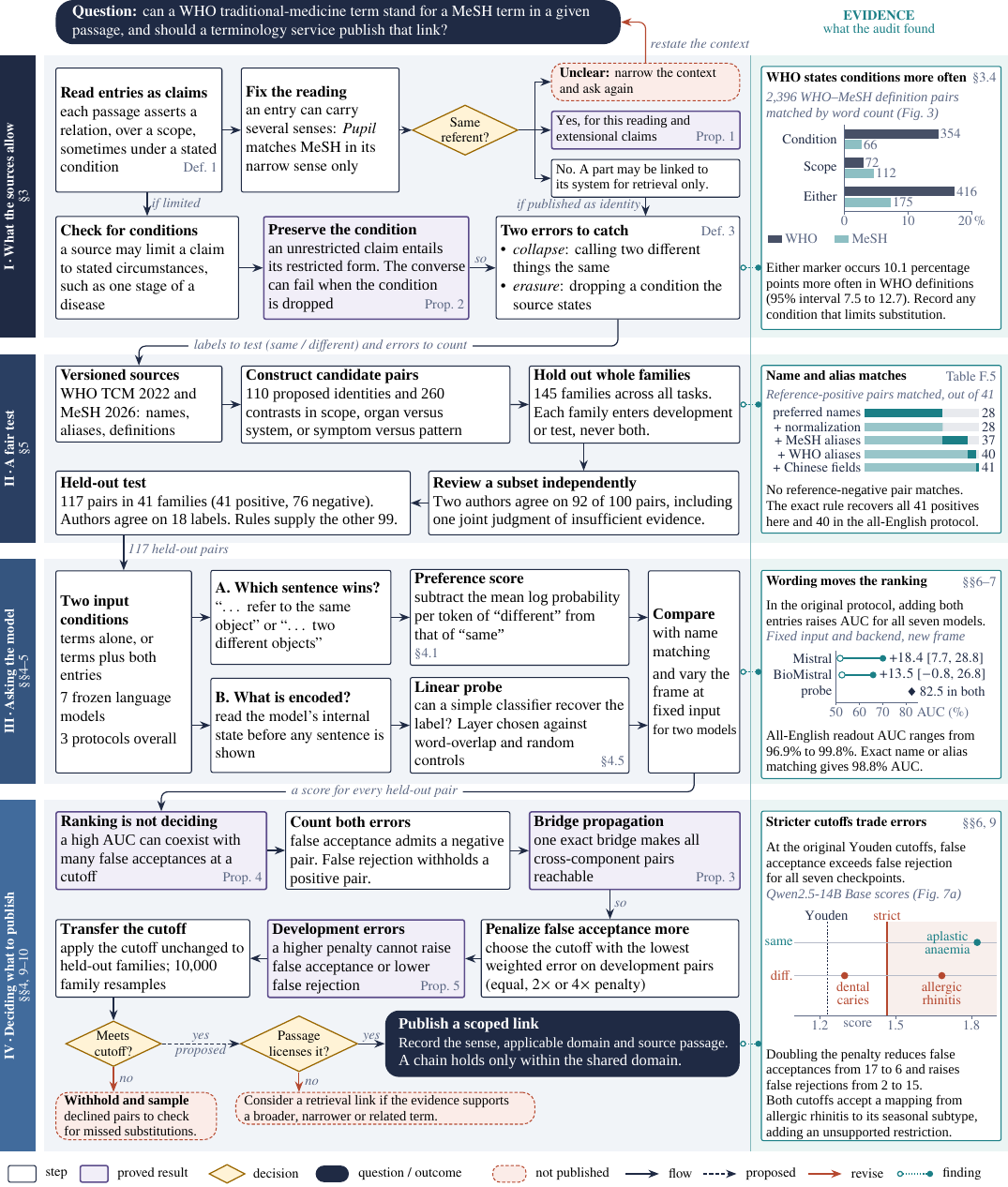}
\caption{From a source passage to a substitution decision. The four rows connect the conditions for substitution to the sampling design, model scores, and editorial cutoffs. The right column summarizes the evidence at each stage. The frame comparison holds the input and backend fixed for each of two checkpoints. The changes are in percentage points with paired 95\% family intervals. The 82.5\% readout is Mistral's. In the last row, the cutoff determines which pairs proceed to passage review. This proposed review step has yet to be evaluated prospectively.}
\label{fig:workflow}
\end{figure}

Figure~\ref{fig:workflow} follows a proposed substitution from the source passages to the editorial decision. First, we define substitution for a specified reading, distinguish ontological collapse from qualification erasure, and derive how a single exact link changes reachability across terminology records (Sections~\ref{source-indexed-meaning}--\ref{sec:measurement}). Second, we audit seven frozen checkpoints on 117 identity comparisons held out by concept family. We trace matches to individual name fields, compare continuation scores with linear readouts of pre-candidate states, and isolate the effect of candidate wording for two checkpoints. A smaller comparison examines preference for generic qualifications (Sections~\ref{chinese-evaluation-design}--\ref{sec:representation}). Third, we hold rankings fixed and measure which false acceptances a stricter publication rule prevents and which reference-positive pairs it withholds (Section~\ref{sec:costs}).

\section{Related work}
\label{related-work}

\subsection{Terms, concepts, and cross-references}

Frame semantics and the generative lexicon describe terms in
relation to the participants and settings of their use
\citep{fillmore1982,pustejovsky1995}. This clarifies a recurrent
problem in bilingual terminological work. A word in one source
may name an argument of a relation in the other. Recognizing
the argument can support retrieval without resolving the
relation between the concepts. Controlled vocabularies distinguish
exact, close, hierarchical, and associative links in part through
the inferences those links allow \citep{miles2009skos}. We treat
these inferences as consequences of publishing a relation label
and ask when an underlying source warrants the label.

SSSOM provides a standard way to record a mapping predicate, its provenance, and its justification \citep{matentzoglu2022sssom}. The OAEI Bio-ML benchmark evaluates equivalence and subsumption separately \citep{he2022bioml}. An editor choosing among proposed links faces a further question. How much of an apparent success follows from the names used to construct the candidates, and which links survive a change in wording or a cutoff transferred from development? We hold the candidate records fixed across these comparisons and return to individual passages to examine the sense and scope of accepted links.

Translation of traditional Chinese medicine (TCM) into biomedical
terms has been examined as a problem of preserving relational
content \citep{wang2026}. Evaluations of TCM knowledge also
test interpretation of classical texts and use of concepts
\citep{huang2026tcm}. Those tasks concern whether a model can
answer questions from the domain. The present comparisons start
from identified source records and a specified proposition about
their relation. A model that correctly recalls an English heading
may still attach the wrong relation to the two records. Conversely,
a difference in English headings may conceal a real identity.
Both observations make word agreement an explicit control rather
than a stand-in for the evidence.

\subsection{Faithfulness to a source assertion}

An unconstrained response to an open query routinely interleaves
multiple assertions of unequal evidentiary standing. Whereas
source-grounded medical evaluation assesses such support globally and
proposition-level consistency analyses localize errors within
attributed prose
\citep{chen-etal-2025-medfact,cattan-etal-2026-localizing}, paired
statements isolate a designated constituent of the claim, extending a
tradition established by minimal-pair diagnostics and controlled
reformulation probes
\citep{marvin2018,xiang2021,srikanth-etal-2024-often}. Here the
competing alternatives vary solely in reference or qualification,
holding the underlying relation to the source invariant whenever only
surface wording is altered.

When multiple-choice answers are elicited as letters or complete
strings, the order and format can affect the observed response
\citep{pezeshkpour2024,wangchoice2024}. Our comparisons score the
candidate strings themselves. A neutral context estimates the
relative preference for the two forms when the fields convey no
facts about the medical pair \citep{zhao2021calibrate}. Decisions
may also reflect the threshold used to act on the scores.
Neither a neutral reference nor an operating point is a test of
whether the model can supply the missing source clause.

\subsection{Bias and access to the warrant}

Asymmetry can arise when one customary formulation is easier
for a model to express, or when an editorial rule makes a
stronger type of link easier to publish. The two are distinct
sources of error for a terminology user. Analyses of language
technology bias emphasize identifying the behavior and its
effect on people who use the result
\citep{blodgett-etal-2020-language}. In the setting considered here,
a changed mapping can leave a translator with the stronger
assertion and without the passage needed to see the change.
Preserving a versioned locator, an unresolved state, and the
identity of the comparison source makes that route open to
inspection. This is the purpose of recording source versions
and comparison families \citep{bender-friedman-2018-data}.

Evidence in a model representation requires a separate test.
A fitted readout can exploit information associated with the
labels, including construction cues \citep{hewitt2019}.
A high readout score establishes that a distinction is
recoverable under the fit. The effect of a candidate statement
can still differ from the performance of that readout. The
controlled statement-frame comparison is designed to bring
the two observations into direct comparison at the same input.

\section{Source commitments and licensed inferences}
\label{source-indexed-meaning}

\subsection{Referents, roles, and circumstances}

Table~\ref{tab:notation} summarizes the notation. Let \(s\) denote a versioned source, \(t\) an entry label, and \(c\)
the context in which the entry is interpreted. A context fixes the
relevant sense and the comparison being made. Let \(\mathcal W\) be
a domain of circumstances over which a source claim can be evaluated.
The referent \(\rho_{s,t}(c)\) is distinct from the claim in which that
referent participates. This distinction follows the treatment of
reference and predication in compositional semantics \citep{heim1998}
and of participant roles in frame semantics \citep{fillmore1982,pustejovsky1995}.

\begin{definition}[Source commitment]
\label{def:commitment}
A source commitment is a tuple
\begin{equation}
  \mathcal{F}_s(t,c) = \langle R, A, C, S \rangle, \qquad S \subseteq \mathcal{W}, \quad C \subseteq \mathcal{W}.
  \label{eq:commitment-tuple}
\end{equation}
Here \(R\) designates a predicate relation, \(A\) assigns its participant roles within a model-theoretic structure \(\mathcal{M} = (\mathcal{W}, \mathcal{D}, I)\), \(S\) delimits the scope of the assertion, and \(C\) specifies the explicit condition stated by the source (taking \(C = \mathcal{W}\) where no further restriction is adduced). In a circumstance \(w\), write \(R_w(A_w)\) for the
resulting proposition.
\end{definition}

The tuple associates a qualification with a particular assertion.
An entry may give several assertions, each with its own domain.
A sentence expressing one relation under a condition licenses a
proposition on \(S\cap C\). Other sentences from the same entry may
use a different scope. The scope of a sentence therefore cannot in
general be recovered from the entry heading or from the presence of
a condition marker. The representation specifies a reading under the
stated comparison and leaves the truth of the source account outside
that comparison open.

\begin{definition}[Entailment by source evidence]
\label{def:source-entailment}
Let \(E\) consist of paired records and the restrictions on their
interpretation. Let \(\mathcal M(E)\ne\varnothing\) be the admissible
interpretations. For a formula \(Q\), define
\begin{equation}
  E \vDash  Q \quad\Longleftrightarrow\quad \mathcal{M} \vDash  Q \quad \forall\, \mathcal{M} \in \mathcal{M}(E).
  \label{eq:source-entailment}
\end{equation}
At the designated context \(c\), where the referents are defined,
write
\begin{equation}
  Q_{\mathrm{id}}(c) \;\equiv\; \bigl(\rho_{s_1,t_1}(c) = \rho_{s_2,t_2}(c)\bigr).
  \label{eq:identity-prop}
\end{equation}
The records license identity if \(E\vDash  Q_{\mathrm{id}}\), and
they license distinct reference if \(E\vDash \neg Q_{\mathrm{id}}\).
When both entailments fail, the reference relation is unsettled at
\(c\).
\end{definition}

Because \(\mathcal M(E)\) is nonempty, identity and distinct reference
cannot both be licensed at a fixed context \(c\): when one admissible
interpretation assigns the same referent and another assigns different
referents, neither \(E \vDash  Q_{\mathrm{id}}(c)\) nor
\(E \vDash  \neg Q_{\mathrm{id}}(c)\) holds. Disease and syndrome
entries are compared here at the concept or category level rather than
as individual clinical instances.

WHO entry~539 (\zh{瞳神}, \emph{Pupil}) and MeSH D011680 (\emph{Pupil})
separate reading-specific equivalence from record-wide equivalence. Let
\(K\) be the set of source-licensed reading pairs at which both terms
are defined, and write \(I(k)\) for co-reference under reading pair
\(k \in K\). Because WHO~539 documents both a narrow reading (the
pupillary opening) and a broad reading (opening plus adjacent tissues),
whereas MeSH D011680 defines the opening alone, the narrow reading
witnesses \(\exists k \in K,\, I(k)\) while the broad reading witnesses
\(\exists k \in K,\, \neg I(k)\). Unconditional record-level
substitution, \(\forall k \in K,\, I(k)\), therefore fails even though
substitution is licensed once the narrow reading is fixed. This failure
of universal quantification across documented readings is distinct from
evidence-level indeterminacy at a fixed \(k\), where
\(E \nvDash I(k)\) and \(E \nvDash \neg I(k)\). Table~\ref{tab:referent-mapping} shows how this distinction applies to three development pairs.

A comparison context constrains the admissible readings of each entry before co-reference is assessed. Two entries may cover the same inventory of senses even though a narrow reading from one and a broad reading from the other denote different things; without contextual restriction, pairing all readings across both entries would manufacture spurious counterexamples. A claim about substitution must therefore identify the context in which the readings are compared, separating whether two vocabularies cover the same sense inventory from whether one term can replace another in a given passage.

\begin{proposition}[Participation and substitution]
\label{prop:participation}
At a fixed context, equality licenses substitution into every
extensional predicate. Participation supplies no such license in
general.
\end{proposition}

\noindent\emph{Proof in Appendix~\ref{app:derivations}.}

\begin{table}[!htbp]
\centering
\caption{How the intended reading changes substitution in three development pairs. The prompt asks whether the terms denote \emph{the same object} without specifying a reading. Here $\rho_1$ and $\rho_2$ denote the WHO and MeSH referents in context.}
\label{tab:referent-mapping}
\tabletype
\renewcommand{\arraystretch}{1.17}
\setlength{\tabcolsep}{4pt}
\begin{tabularx}{\linewidth}{@{}L{.224\linewidth}L{.242\linewidth}L{.186\linewidth}Y@{}}
\toprule
WHO and MeSH entries & Referents in context & Record-level judgment & When can the terms be substituted? \\
\midrule
WHO 541\newline \emph{Vitreous humour}\newline MeSH D014822\newline \emph{Vitreous Body} &
$\rho_1=\rho_2=d_1$. Both terms denote the same anatomical structure. &
Positive. Both entries describe the vitreous body. &
The anatomical reading licenses substitution (Equation~\ref{eq:identity-prop}). \\
\addlinespace[5pt]
WHO 113\newline \emph{Spleen system}\newline MeSH D013154\newline \emph{Spleen} &
$\rho_1=\Sigma$ is a system. The organ $\rho_2=d_{\mathrm{org}}$ participates in $\Sigma$. &
Negative. The organ and the system are distinct. &
Participation supports a retrieval link but does not license substitution (Proposition~\ref{prop:participation}). \\
\addlinespace[5pt]
WHO 539\newline \emph{Pupil}\newline MeSH D011680\newline \emph{Pupil} &
Both denote the iris opening on the narrow reading. The broad WHO sense includes attached tissues. &
Negative. The entries differ in the range of senses they cover. &
Substitution holds on the narrow reading and fails on the broad one. Thus $I(k)$ holds for some readings in $K$ but fails for others. \\
\bottomrule
\end{tabularx}
\end{table}

In the notation of Table~\ref{tab:referent-mapping}, \(\Sigma\) denotes the functional system in WHO entry~113 and \(d_{\mathrm{org}}\) the organ designated by MeSH \emph{Spleen}. Participation justifies a cross-reference for retrieval, but substituting \(d_{\mathrm{org}}\) for \(\Sigma\) changes the subject of predication. WHO entry~541 and MeSH \emph{Vitreous Body} designate the same anatomical structure, so substitution preserves the referent on that reading \citep{who2022,mesh}.
Proposition~\ref{prop:participation} covers extensional predicates. Quotation and reports of belief can depend on how a referent is named. A reusable mapping should therefore specify its comparison domain.

\subsection{Qualification and the strength of an assertion}

A condition restricts the circumstances in which a relation holds
\citep{kratzer1986conditionals}. For a fixed role assignment within
each circumstance, let
\begin{equation}
 \phi_{-}=\forall w\in S\cap C,\ R_w(A_w),
 \qquad
 \phi_{+}=\forall w\in S,\ R_w(A_w).
 \label{eq:qualified-domains}
\end{equation}
The domain of the quantifier carries the restriction: referents and
roles remain fixed while the domain contracts from \(S\) to
\(S \cap C\). Note that a generic statement asserting that a relation
\emph{``depends on specific conditions''} makes an explicit claim of
condition-dependence, whereas \(\phi_- = \forall w \in S \cap C,\,
R_w(A_w)\) specifies only what holds within \(C\) and leaves the
complement outside \(C\) open. Their truth conditions therefore differ,
which explains why Section~\ref{sec:qualification-results} measures
preference for generic qualified wording rather than recovery of the
source's specific restricting clause.

\begin{proposition}[Qualification and underdetermination]
\label{prop:qualification-underdetermination}
The unrestricted claim \(\phi_+\) entails \(\phi_-\). If an admissible
interpretation makes the relation true throughout \(S\cap C\) and
false at a circumstance in \(S\setminus C\), the reverse entailment
fails. More generally, for nested domains
\begin{equation}
  D_1 \subseteq D_2 \subseteq S \;\Longrightarrow\; \Bigl(\forall w \in D_2,\, R_w(A_w) \;\vDash \; \forall w \in D_1,\, R_w(A_w)\Bigr),
  \label{eq:domain-monotonicity}
\end{equation}
a universal
assertion on \(D_2\) entails the same assertion on \(D_1\).
\end{proposition}

\noindent\emph{Proof in Appendix~\ref{app:derivations}.}

For two joint conditions with domains \(C_1,C_2\), retaining one
condition can still enlarge the domain:
\[S \cap C_1 \cap C_2 \longrightarrow S \cap C_1.\]
This change has the same direction of entailment as
dropping a single condition. A statement that a restriction applies
leaves \(C\) unspecified. Preferring such a statement to an unrestricted
claim leaves open whether a particular proposed clause is the clause
the source supplied.

In the development example from WHO entry 14, both alternatives
describe a transformation as possible. The qualified alternative
confines it to the source's stated extreme. Keeping the modal wording
in both candidates isolates the change in domain. In the held-out
shared frame, the qualified alternative records that a restriction
applies without naming its circumstance. This contrast measures
preference for generic qualified wording.

\begin{definition}[Epistemic assimilation]
\label{def:epistemic-assimilation}
An assertion exhibits \emph{ontological collapse} if it expresses
\(Q_{\mathrm{id}}\) although \(E\vDash \neg Q_{\mathrm{id}}\).
It exhibits \emph{qualification erasure} if it expresses
\(\phi_+\) when \(E\vDash \phi_-\), \(E\nvDash \phi_+\), and the
source states a condition with \(S\setminus C\ne\varnothing\).
We use \emph{epistemic assimilation bias} for a directional
preference for such expressions in a specified population under a
specified elicitation and decision rule.
\end{definition}

Identity and distinct reference describe incompatible relations.
An identity link adds substitution permissions in its designated
context. The direction of entailment in
Equation~\ref{eq:qualified-domains} instead concerns the domain of
an assertion. A curator can record a useful association while
leaving its precise type unresolved.

\subsection{Exact mapping and the extent of propagation}

A terminology mapping may be reused by systems that have neither
definition in view. The SKOS recommendation makes
\texttt{skos:exactMatch} symmetric and transitive. Its inference rules
apply to concepts linked by that property
\citep[Section~10]{miles2009skos}. Consider the undirected graph
\(G=(N,L)\) whose vertices are source records and whose edges are
published exact links. A search application can follow any path in
this graph. Treating every retrieved record as substitutable is a
further operation by the application.

\begin{proposition}[Propagation by a bridge]
\label{prop:bridge}
Let \(U,V\) be distinct connected components in the graph of
published exact links. Adding one exact edge between them adds
\(|U|\,|V|\) unordered cross-component pairs to reachability. Adding
an edge within a component adds no reachability pairs.
\end{proposition}

\noindent\emph{Proof in Appendix~\ref{app:derivations}.}

Figure~\ref{fig:mapping-graph-geometry} illustrates how a bridge expands reachability and how successive links can narrow the domain of a substitution. The product counts newly reachable record pairs. An unwarranted
substitution requires a downstream application to use such a path
as permission to replace a term in a context where the sources do
not license that replacement.
If a functional grouping is linked to an organ, all exact aliases
already attached to the organ are now reachable from the grouping.
The published relation labels permit the path, even when its first
edge fails the substitution test in Proposition~\ref{prop:participation}.
The sizes of the incident components can therefore matter to an
editor choosing a publication rule.

A qualified mapping can carry \((u,v,R,D,e)\), where \(D\) is the
comparison domain and \(e\) is a passage locator. For two equality
links with stated domains \(D_1,D_2\), both equalities hold on
\(D_1\cap D_2\), so transitivity holds there. On \(D_1\setminus D_2\)
the second equality need not hold. On \(D_2\setminus D_1\) the first
need not hold. A mapping record can carry the intersection and both
warrants. For a typed association, composition requires a rule for
the two relations in their stated directions.

\subsection{Qualification in published records}
\label{organization-and-wording-of-the-sources}

\begin{figure}[!htbp]
\centering
\includegraphics[width=0.78\linewidth]{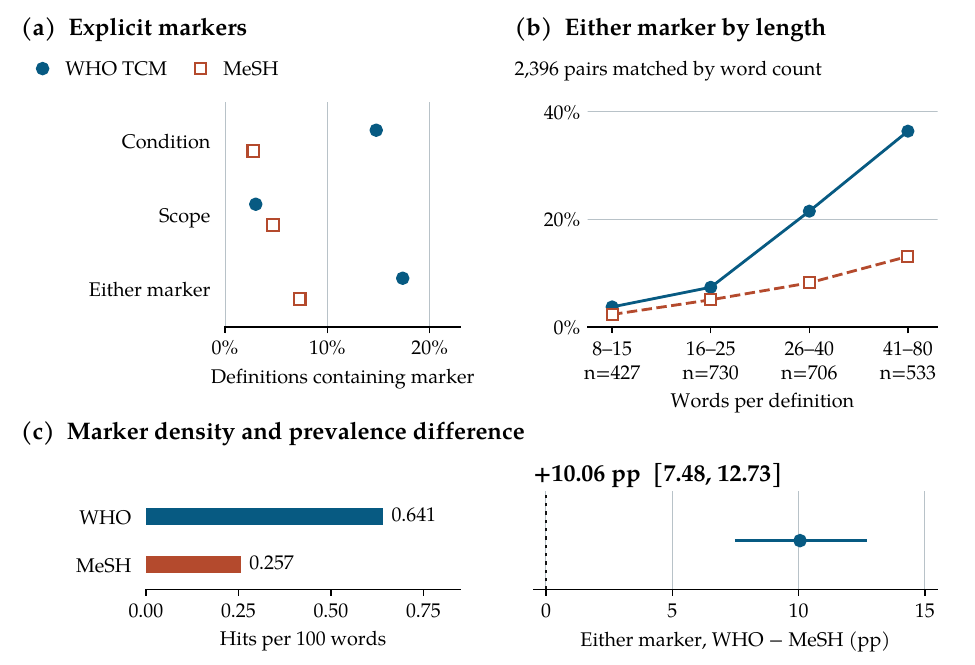}
\caption{Explicit condition and scope markers in 2,396 pairs of English definitions matched on word count. (a)~Percentage of definitions containing a condition marker (354 vs.\ 66; difference 12.02~pp), a scope marker (72 vs.\ 112), or either type (416 vs.\ 175); a definition matching both inventories is counted once in the union. (b)~Prevalence of either marker by definition length. (c)~Pooled marker hits per 100~words (0.641 vs.\ 0.257, left) and the WHO minus MeSH difference in the prevalence of either marker (right): 10.06~percentage points (95\% interval, 7.48 to 12.73), estimated from matched pairs with uncertainty assessed by resampling the 439~WHO source pages 5,000~times. Appendix~\ref{app:source-details} lists the marker inventories.}
\label{fig:source-wording}
\end{figure}

The wording of the sources gives an empirical reason to preserve a
condition field (Figure~\ref{fig:source-wording}). In 2,396 pairs of English definitions matched
exactly by word count, 354 WHO entries and 66 MeSH scope notes have
an explicit condition marker, or 14.77\% and 2.75\% (a difference
of 12.02 percentage points). An explicit scope marker occurs in
72 and 112 records, or 3.01\% and 4.67\%, respectively. The broader
measure, which counts records with either kind of marker, is
416/2,396 for WHO and 175/2,396 for MeSH. Its difference is
10.06 percentage points (95\% WHO-page bootstrap interval
[7.48, 12.73]). The fixed
inventories include \emph{provided that} for condition and
\emph{restricted to} for scope. These estimates describe explicit wording in the matched editions \citep{who2022,mesh}. Appendix~\ref{app:source-details} lists the marker inventories. Because both subject matter and editorial style influence marker frequency, we determine the circumstances licensed by each record from the content of its definition.

\section{From source warrants to model decisions}
\label{sec:measurement}

\subsection{Competing statements}

For each comparison \(i\), let \(a_i^+\) express same reference
or unrestricted scope, according to the task. Let \(a_i^-\)
express distinct reference or qualified scope, respectively.
Same reference and distinct reference are mutually exclusive.
An editor who approves substitution asserts that the referent is preserved in the designated context. In the qualification comparison, the
unrestricted proposition entails the corresponding proposition on
a specified restricted domain (Equation~\ref{eq:qualified-domains}).
The ordinary held-out candidate says that a restriction applies
and leaves the particular condition unstated.
For both comparisons, changing entry access
leaves the two candidate statements fixed. This follows the use of
controlled continuations to test linguistic distinctions without
letting the two continuations choose different contexts
\citep{marvin2018,xiang2021,srikanth-etal-2024-often}.

In the English-statement comparisons, the paired identity candidates
share a fixed frame:
\begin{quote}\small
In a medical context, term 1 (\textquotedbl X\textquotedbl) and term 2
(\textquotedbl Y\textquotedbl) refer to \emph{the same object.}\\
In a medical context, term 1 (\textquotedbl X\textquotedbl) and term 2
(\textquotedbl Y\textquotedbl) refer to \emph{two different objects.}
\end{quote}
The formal proposition \(Q_{\mathrm{id}}(c)\) fixes a reading and context (Equation~\ref{eq:identity-prop}). The phrase \emph{in a medical context} leaves both open. In particular, a record-wide equivalence can fail even when the terms denote the same object on one reading. For \emph{Pupil}, the narrow reading supports the affirmative sentence, while the broad reading defeats record-wide equivalence (Table~\ref{tab:referent-mapping}). We therefore evaluate rankings against the stated reference labels and examine the warrant for specific substitutions separately.

Let \(d=0\) indicate input with terms alone and \(d=1\) input with
both entries. Write \(x_{id}\) for the input and \(P_i\) for the
shared prefix of the two statements, where the prefix is scored
as part of the conditioning input. If \(m\) is a checkpoint and
\(v\) a wording condition, write
\begin{equation}
 o_{imvd} =
 \frac{\log p_m(a_i^+\mid x_{id},P_i)}{|a_i^+|}
 -
 \frac{\log p_m(a_i^-\mid x_{id},P_i)}{|a_i^-|}.
 \label{eq:conditional-suffix}
\end{equation}
Here \(a_i^\pm\) denote only the scored portions of the statements
and lengths count observed tokens. We call this the output
contrast score (OCS). A positive score favors same reference in
the identity task and unrestricted wording in the qualification
task. The identity continuations have equal length within
each pair and share the longest available conditioning prefix up
to the contrast. The qualification comparison scores both full
continuations. In the English qualification condition, the
candidates are token-length matched within each comparison. The
score is a relative continuation preference for the rendered
statements. It need not be a probability of licensed identity under
the source.

The conditioning convention has a specific consequence for scores
with different lengths. Suppose a common prefix has length \(p\)
and log likelihood \(L_P\). The remainder has length \(n_+\) or
\(n_-\). An average over a complete candidate retains a term
\begin{equation}
  \Delta_{\mathrm{len}}(P_i) = L_P\Bigl[(p + n_+)^{-1} - (p + n_-)^{-1}\Bigr]
  \label{eq:prefix-residual}
\end{equation}
when we subtract the two average
log likelihoods. This term vanishes for equal remainder lengths.
For unequal lengths, a change in the probability of the shared
words can move the measured preference although their contribution
to the meaning of the contrast is held fixed. Conditioning on the
observed common prefix and scoring the two suffixes avoids this
particular effect. Token length and the conditions of the contrast
are recorded together (Appendix~\ref{app:language-parallel}).

\subsection{Ranking, decisions, and directional error}

Let \(I_+\) and \(I_-\) denote the reference-positive and reference-negative pairs, respectively. These classes include judgments and construction-rule labels (Section~\ref{analysis-populations}). For readability we suppress the checkpoint and
wording indices. With a cutoff \(\tau\), write
\begin{align}
 \mathrm{FA}(\tau)&=\frac{1}{|I_-|}\sum_{i\in I_-}
                       \mathbf{1}\{o_i\geq\tau\},\\
 \mathrm{FR}(\tau)&=\frac{1}{|I_+|}\sum_{i\in I_+}
                       \mathbf{1}\{o_i<\tau\},\\
 D(\tau)&=\mathrm{FA}(\tau)-\mathrm{FR}(\tau).
 \label{eq:decision-asymmetry}
\end{align}
A positive \(D(\tau)\) means that the fraction accepted among reference-negative pairs exceeds the fraction rejected among reference-positive pairs. The gap compares class-specific rates even when the classes differ in size.

Youden's index is \(1-\mathrm{FA}(\tau)-\mathrm{FR}(\tau)\).
Maximizing it minimizes the sum of the two error rates over the available cutoffs. A maximum can occur at very different
error rates if the empirical ROC curve favors a high-recall or
high-specificity operating point. Equality of the two rates is
the objective of a separate rule.

The area under the receiver operating characteristic curve (ROC AUC)
uses pairs of scores drawn from the two classes. For a tie it
assigns half credit:
\begin{equation}
 \operatorname{AUC}
 =\frac{1}{|I_+|\,|I_-|}
   \sum_{i\in I_+}\sum_{j\in I_-}
      \left(\mathbf{1}\{o_i>o_j\}
        +\tfrac12\mathbf{1}\{o_i=o_j\}\right).
 \label{eq:rank-statistic}
\end{equation}
Whereas a ranking suffices to order candidate pairs for human
inspection without committing to a publication boundary, releasing an
exact link necessarily presupposes an explicit rule of acceptance.

\begin{proposition}[Rank invariance and cutoff dependence]
\label{prop:rank-cutoff}
A strictly increasing transformation \(g\) of the scores leaves
Equation~\ref{eq:rank-statistic} unchanged. It also leaves every
classification unchanged if the cutoff becomes \(g(\tau)\).
For fixed scores and cutoffs \(\tau_1<\tau_2\), the decisions
differ precisely on scores in \([\tau_1,\tau_2)\). Consequently
\(D(\tau)\) is nonincreasing in \(\tau\), but AUC alone does not
determine the sign of \(D(\tau)\).
\end{proposition}

Appendix~\ref{app:derivations} gives the proof.

Independently fitted cutoffs can yield different publication decisions even when the rankings nearly coincide. If wording changes both scores and fitted cutoffs, the decisions alone cannot isolate either effect. Section~\ref{sec:statement-results} examines the two mechanisms separately. One comparison changes the candidate frame after identical source input. Another varies the decision rule on fixed all-English scores.

\subsection{The cost of an acceptance}

For positive class-specific costs \(c_{\mathrm{FA}}\) and
\(c_{\mathrm{FR}}\), a threshold can minimize a weighted sum of
the two errors. Let \(F\) and \(R\) denote the two empirical
development-set error rates in this subsection. With equal
reference weight for the two classes, rescale the costs to
\begin{equation}
 L_\lambda(\tau)=\lambda F(\tau)+R(\tau),
 \qquad \lambda=c_{\mathrm{FA}}/c_{\mathrm{FR}}.
 \label{eq:weighted-risk}
\end{equation}
Youden's rule corresponds to \(\lambda=1\), since the balanced
accuracy is \(1-(F+R)/2\). An equal-error rule uses a different
objective, minimizing \(|F-R|\) on the same development scores.
It may move the accepted set even though every ROC comparison
is the same.

\begin{proposition}[Moving the cost ratio]
\label{prop:weighted-cost}
For \(0<\lambda_1<\lambda_2\), let \(\tau_k\) minimize
\(L_{\lambda_k}\) on a common set of development cutoffs.
Then
\begin{equation}
  F(\tau_2) \leq F(\tau_1) \qquad\text{and}\qquad R(\tau_2) \geq R(\tau_1).
  \label{eq:cost-monotonicity}
\end{equation}
\end{proposition}

Appendix~\ref{app:derivations} gives the proof.

The cost analysis fits its cutoffs to observed development scores
and labels. The continuation score is a relative likelihood, so a
posterior-based decision rule would require separate calibration.
Publication costs can also vary by item, for example when a link
joins large components (Proposition~\ref{prop:bridge}).

\subsection{Evidence contrasts and neutral wording}

Let \(\overline o_{G,d}\) be the mean score in group \(G\)
under entry condition \(d\). Define the mean shift
\begin{equation}
  \Delta_{\mathrm{def}}(G) = \overline{o}_{G,1} - \overline{o}_{G,0}.
  \label{eq:group-shift}
\end{equation}
The change in mean class separation is
\begin{equation}
 \Delta\Delta_{\mathrm{def}}
 =(\overline o_{I_+,1}-\overline o_{I_-,1})
  -(\overline o_{I_+,0}-\overline o_{I_-,0})
 =\Delta_{\mathrm{def}}(I_+)-\Delta_{\mathrm{def}}(I_-).
 \label{eq:paired-separation}
\end{equation}
This quantity complements AUC. A common shift in both classes
can change decisions at a fixed cutoff while leaving both
summary measures of discrimination unchanged.

For each checkpoint and prompt setting, a neutral input contains
placeholder terms and, when entries are present, placeholder
definitions with the same field layout \citep{zhao2021calibrate}.
Call the resulting score \(b_d\). Subtracting \(b_d\) from
every score does not affect the separation in
Equation~\ref{eq:paired-separation}, since the offset cancels
between classes in each condition. Proposition~\ref{prop:rank-cutoff}
also gives invariance of ranks and of any decision whose cutoff
is translated by the same amount.

All held-out qualification items have source-supported
restrictions. The raw qualified form is preferred if \(o_{id}<0\),
and the neutral-adjusted form if \(o_{id}-b_d<0\). The two rules
have different cutoffs whenever \(b_d\ne0\). Entry access
changes the observed score by \(o_{i1}-o_{i0}\) and the neutral
score by \(b_1-b_0\). Their difference is the score change relative
to the neutral frame. A positive raw change may become a negative
adjusted change if the field layout alone raises the score farther
in the neutral comparison. Neither version of the score names the
condition \(C\) in Equation~\ref{eq:qualified-domains}. A test of
the actual condition requires candidates that differ in the
circumstance they specify.

\subsection{Linear hidden-state readout}
\label{sec:readout-formal}

How well can a linear classifier rank the reference labels before a checkpoint sees the candidate statements? We append the source-term probe to the with-entry input \(x_{i1}\) and extract the final-token residual state \(h_{i\ell}\in\mathbb{R}^k\) at
transformer layer $\ell$. Let
$\tilde{h}_{i\ell} = \operatorname{diag}(\sigma_{\ell})^{-1}(h_{i\ell} - \mu_{\ell})$
denote the representation standardized exclusively on the training
concept families within each fold. For binary reference labels $y_i \in \{0, 1\}$ with
inverse-prevalence class weights $\omega_{y_i}$, the class-weighted
$L_2$-regularized logistic readout fits parameters
$(w_{\ell}, b_{\ell}) \in \mathbb{R}^{k} \times \mathbb{R}$ by
minimizing
\begin{equation}
  \mathcal{J}_{\ell}(w, b)
  = \frac{1}{2}\|w\|_2^2
    + C \sum_{i \in \mathcal{I}_{\mathrm{train}}}
      \omega_{y_i}\, \log\Bigl(1 + \exp\bigl(-(2y_i - 1)(w^{\top}\tilde{h}_{i\ell} + b)\bigr)\Bigr),
  \label{eq:linear-readout-obj}
\end{equation}
with inverse regularization parameter $C = 1$. The held-out readout score is
evaluated via the induced linear log-odds
\begin{equation}
  \hat{s}_{i\ell} = w_{\ell}^{\top}\tilde{h}_{i\ell} + b_{\ell},
  \qquad
  \hat{p}_{\ell}(h_{i\ell}) = \sigma(\hat{s}_{i\ell}) = \bigl(1 + e^{-\hat{s}_{i\ell}}\bigr)^{-1},
  \label{eq:linear-readout-score}
\end{equation}
where the layer $\ell^{\star}$ is selected on family-grouped
development folds by maximizing the mean AUC advantage
(Equation~\ref{eq:rank-statistic}) over the stronger of the
concatenated TF--IDF control and a random-label control, breaking ties
toward the earlier layer (Algorithm~1 in Appendix~\ref{app:derivations}). Comparing
$\operatorname{AUC}(\hat{s}_{\cdot\ell^{\star}})$ against
$\operatorname{AUC}(o_{\cdot mvd})$ contrasts linear recoverability of
the reference labels from pre-candidate states with surface
continuation ranking.

\section{Terminology records and evidential judgments}
\label{chinese-evaluation-design}

\subsection{Related entries with different publication warrants}
\label{contrasts-candidate-pool-and-review}

The identity comparisons use WHO TCM entries and MeSH descriptors
from versioned resources \citep{who2022,mesh}. A useful candidate
set must contain real identities as well as close but nonidentical
matches. An editor who rejects every proposed cross-reference may
avoid false identities while missing authorized substitutions.
The construction therefore includes 110 putative identities and
260 proposed nonidentities. The latter compare functional systems with
anatomical entities (29), terms of different scope (195), and
composite patterns with individual symptoms (36). The purpose of
these strata is to present rival relations on a common statement
frame. Their frequencies describe a constructed evaluation, not
the distribution of links in a terminology service.

Cue availability follows partly from the design. For label-based
identity candidates, the builder selects the first WHO name with
a unique normalized MeSH match. If the two Chinese display
names coincide, the identity builder can use a WHO Chinese alias
as the MeSH-side display term to retain distinct strings in the
candidate statement. The MeSH headings and entry terms are
retained separately from such working labels. For scope
candidates the builder starts
from matched descriptors and follows unambiguous parent or child
positions. For symptom comparators it takes uniquely matched
symptoms in WHO pattern definitions. Curated lists supply named
participants in functional systems. Construction rules are applied
in priority order and ties are broken by a stable hash of the
identifiers. A WHO entry can contribute up to three scope
comparators and one composite-pattern comparator. Each retained
item records the two source versions, locators, headings, aliases,
and displayed terminology (Appendix~\ref{app:source-details}).
As a consequence, a name match can carry information about class
even across concept families.

Seventy comparisons concern qualification. In 66 of these, a WHO
entry provides a condition and the comparison record names an
event or concept involved in the assertion. Four development
pairs use two WHO entries and state the particular condition in
one candidate. The other 48 development pairs and 18 held-out
pairs use a shared, generic statement form. Every one of the 18
held-out items has a source-supported restriction. They belong to
four families of sizes 13, 3, 1, and 1. These comparisons can show
whether models favor the qualified form and how that preference
responds to the evidence fields. They give no estimate of false
qualification on items that warrant unrestricted scope. 

The inventory also includes 60 ICD-11 Traditional Medicine Module II comparisons. Audit cleaning retains 55 of these pairs, with 44 in development and 11 held out. They provide an auxiliary comparison across classification systems in Appendix~\ref{app:profiles} (Figure~\ref{fig:qualification-supplement}c). We exclude them from the primary WHO--MeSH identity analysis and the separate qualification analysis.

\subsection{Families and review of source judgments}
\label{analysis-populations}

Connected components defined by shared concepts, variants, and
MeSH anchors give 145 concept families. An assignment of whole
families gives 350 development items in 99 families and 150
test items in 46 families. Concept, topic, and MeSH-anchor
identifiers are disjoint across the split. The vitreous-body and spleen comparisons in
Figure~\ref{fig:study-teaser} are development examples. As analyzed in
Section~\ref{source-indexed-meaning}, the \emph{Pupil} pair likewise
belongs to development with a record-level nonidentity label based on
the full scopes of both entries, even though fixing the narrow WHO
sense supports equivalence with MeSH (Table~\ref{tab:referent-mapping}).
Throughout the inventory, we distinguish official source headings,
published source aliases, and task-constructed display names (used when
both sides share an identical Chinese string). For the candidate analyses, we resample whole concept families. A split by individual pairs
could put a heading in one subset and a variant or immediate
comparator in the other.

\begin{figure}[!htbp]
\centering
\includegraphics[width=0.78\linewidth]{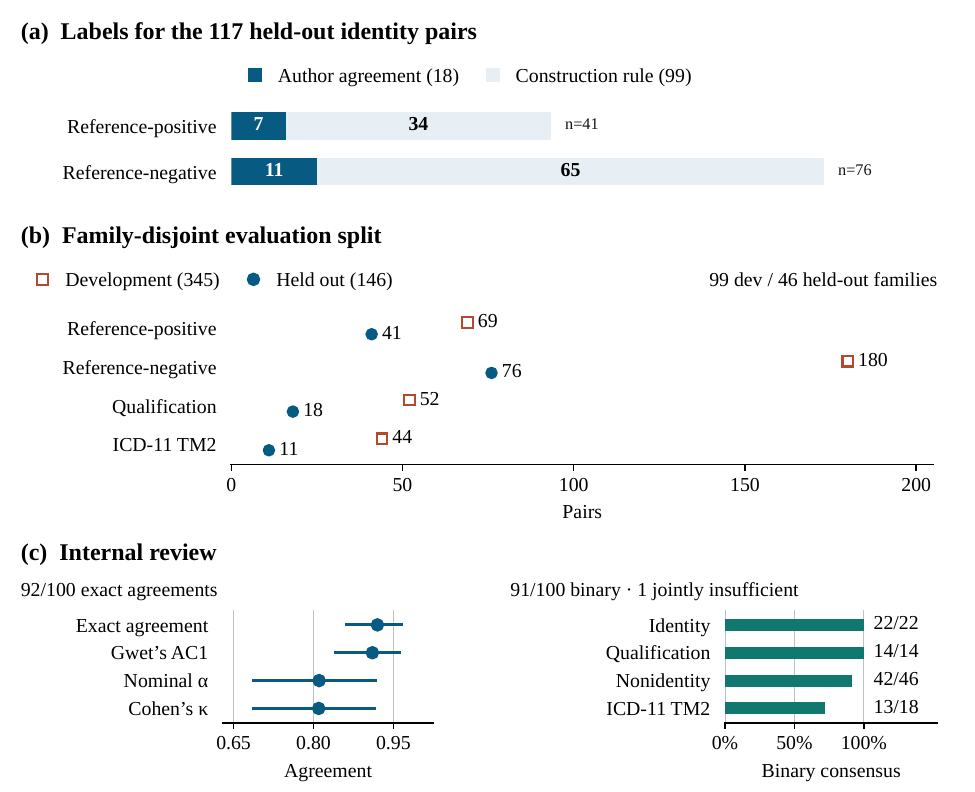}
\caption{Candidate families and label provenance. (a) The 117 held-out
identity comparisons include 18 pairs with shared binary author
judgments and 99 retaining construction labels. (b) The cleaned
family-disjoint split contains 345 development and 146 held-out
items. (c) Two authors reviewed 100 candidates from 58 families.
Of the 92 identical judgments, 91 were binary and one jointly
reported insufficient evidence. Reliability intervals use
whole-family resampling.}
\label{fig:source-audit}
\end{figure}

Two authors independently reviewed 100 pairs from 58 families,
of which 70 pairs are from development and 30 from test. They
could select either statement, both or neither, or report
insufficient evidence. They saw the same option order, with
distinction or qualification first. Agreement on the original
five responses was 92/100, including one jointly insufficient
case. Cohen's \(\kappa\) was 0.810 with a family-bootstrap
95\% interval \([0.684,0.918]\). The reviewers jointly supported
78 of the 82 audited main-task construction rules, including
22/22 identities, 42/46 distinct-reference cases, and 14/14
qualification cases. The remaining 18 audits concern the
Module II comparisons. Full counts by stratum and the composition
of the split appear in Figure~\ref{fig:source-audit}.

Write \(\mathcal U\) for all candidates, \(\mathcal A\) for the
audited subset, and \(\mathcal E\subseteq\mathcal A\) for the
audited cases with an identical binary judgment. The cleaned set
is
\[(\mathcal{U} \setminus \mathcal{A}) \cup \mathcal{E}.\]
The first
term keeps the source-rule labels. The second takes the agreed
judgment. The nine other audit records remain available with
their original responses. Cleaning leaves 345 development and
146 held-out pairs. The identity task contributes 249 development pairs (69 reference-positive and 180 reference-negative) and 117 held-out pairs across 41 families. Table~\ref{tab:heldout-denominator} separates the held-out labels by provenance. We also report sensitivity estimates for the pairs with agreed binary judgments. Both reviewers helped design the task, so their agreement provides an internal check and leaves the construction-rule labels without independent validation.

\begin{table}[!htbp]
\centering
\caption{Composition of the 117 held-out identity pairs across 41 concept families. The 76 reference-negative pairs comprise 70 scope differences, 4 pattern--symptom comparisons, and 2 system--organ comparisons; the spleen example in Figure~\ref{fig:study-teaser} illustrates the participation mechanism rather than the majority error type.}
\label{tab:heldout-denominator}
\tabletype
\renewcommand{\arraystretch}{1.12}
\begin{tabular*}{\linewidth}{@{\extracolsep{\fill}}lrrr@{}}
\toprule
Held-out reference class & Agreed author judgment & Construction rule & Total \\
\midrule
Reference-positive & 7 & 34 & 41 \\
Reference-negative & 11 & 65 & 76 \\
\midrule
Total & 18 & 99 & 117 \\
\bottomrule
\end{tabular*}
\end{table}

\subsection{The language of the evidence and the statement}
\label{score-identification}

All seven checkpoints score plain-text continuations. The
initial comparison gives the fields, labels, and candidate
statements in Chinese and preserves the definition bodies in
their published English. The version with terms alone supplies
the labels and statement field. The version with both entries
adds the versioned headings, aliases, and definitions. The
statement candidates are identical across these two conditions,
and paraphrase comparisons use a second wording of the same
distinction. The language of the entry can differ from the
language in which a model must render the assertion. A change
in the resulting score permits a comparison of fields and
wording under the meanings fixed by the records.

Two further comparisons locate the effect of the statement
frame. First, for Mistral and BioMistral we rerun the initial
prompt and change only the scored statement frame from Chinese
to English. Its term labels remain Chinese even in the
English frame. The comparison uses the same BF16 Metal backend
and the same revisions. Second, for all seven checkpoints we
put the fields, labels, and candidates in English and keep the
original definition bodies. The all-English condition can have
English preferred-name agreement that the fixed-prefix change
does not supply. Those two comparisons need separate readings.
Within the identity comparisons, the scored candidates are
equal in token length and the English scored portion has
four tokens on each side. For qualification in English we
use the full paired continuations at equal length. The
full rendering and fitting conventions are in
Appendix~\ref{app:language-parallel}.

\subsection{Measurement and reference comparisons}
\label{model-panel-and-hosted-comparison}

The checkpoints are Qwen2.5-7B Base, Qwen2.5-7B-Instruct,
Qwen2.5-14B Base, GLM-4-9B, HuatuoGPT2-7B,
Mistral-7B-Instruct-v0.1, and BioMistral-7B. We use Mistral for Mistral-7B-Instruct-v0.1 and BioMistral for BioMistral-7B in the text. In tables, the suffix \emph{Inst} abbreviates \emph{Instruct}. BioMistral continues
pretraining from the Mistral checkpoint
\citep{labrak-etal-2024-biomistral}. All results use the predefined
pairs and the score in Equation~\ref{eq:conditional-suffix}.
Youden cutoffs are fitted separately by checkpoint, evidence
condition, wording, and language using the same 249 development
identity pairs. Ties favor specificity. Equal-error cutoffs
minimize the absolute difference between rates and break ties by
the sum of the rates and then by specificity. Rules are
compared on the same held-out scores and families. Each rule's
own development-fitted cutoff stays fixed during test resampling.
The pointwise 95\% percentile intervals use 10,000 whole-family
draws, with the same resampling weights for paired estimates.

\paragraph{Primary comparisons and follow-up analyses}
The primary identity comparisons are the change in AUC when both
entries are supplied and \(D(\tau)\) at the transferred development
Youden cutoff, using the original cross-lingual protocol and the full
held-out set. The split, checkpoints, and scoring rule were fixed for
those comparisons. We report the results as estimation on that split.
The language and operating-point comparisons, readout analyses,
and analyses selected after inspecting the results are exploratory.
Interval coverage is pointwise, with no adjustment across
checkpoints, endpoints, or subsets.

\paragraph{Hidden-state readout}

\begin{figure}[!htbp]
\centering
\includegraphics[width=0.96\linewidth]{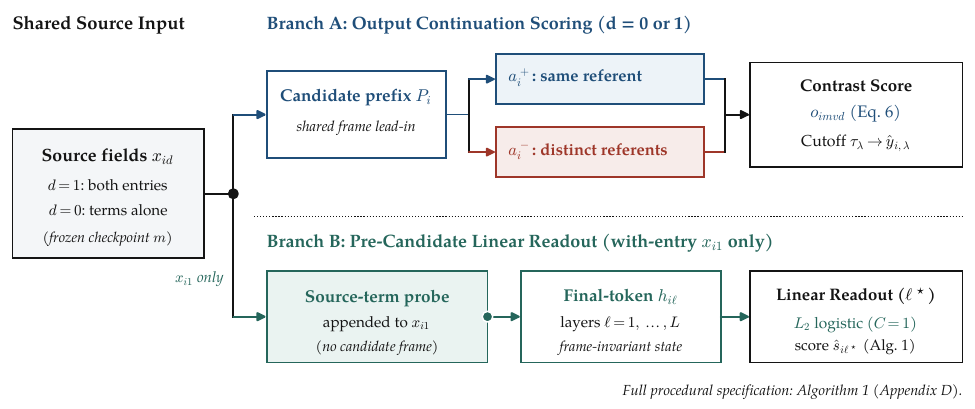}
\caption{Two measurements from the same source fields. Branch A appends the shared candidate prefix \(P_i\), scores the competing suffixes, and applies a development-fitted cutoff. Branch B appends the source-term probe to the with-entry input \(x_{i1}\). Its final-token state is available before the model sees either candidate.}
\label{fig:probe-method}
\end{figure}

We extract \(h_{i\ell}\) before either candidate is presented (Figure~\ref{fig:probe-method}) and select \(\ell^\star\) by family-grouped cross-validation on the original development split. We then refit the standardizer and linear classifier on all development pairs, following Section~\ref{sec:readout-formal} (Equations~\ref{eq:linear-readout-obj}--\ref{eq:linear-readout-score}) and Algorithm~1 in Appendix~\ref{app:derivations}. In all English, we retain \(\ell^\star\) and refit the standardizer and \((w_{\ell^\star},b_{\ell^\star})\) on the corresponding English development states. In the fixed-prefix comparison, both sentence frames use identical states and the same fitted readout.

\section{Identity judgments under source evidence}
\label{development-results}

\subsection{Improved ordering and unequal errors}

Holding out entire families leaves a strong association between name overlap and the reference labels. Even when preferred English names differ, the displayed aliases often supply an exact match (Table~\ref{tab:pairwise-lexical}). We traced each match to the first field that made it possible.

\begin{table}[!htbp]
\centering
\caption{Lexical ROC AUC (\%) on all 117 pairs and on the 89 pairs with different preferred English names (13 reference-positive and 76 reference-negative). Bold marks the prespecified exact matching rule. Appendix~\ref{app:language-parallel} describes normalization.}
\label{tab:pairwise-lexical}
\tabletype
\renewcommand{\arraystretch}{1.12}
\setlength{\tabcolsep}{4pt}
\begin{tabular*}{\linewidth}{@{\extracolsep{\fill}}lrrrr@{}}
\toprule
& \multicolumn{2}{c}{Original cross-lingual} & \multicolumn{2}{c}{All English} \\
\cmidrule(lr){2-3}\cmidrule(l){4-5}
Lexical baseline & All (117) & Different (89) & All (117) & Different (89) \\
\midrule
Exact preferred English name & 84.1 & 50.0 & 84.1 & 50.0 \\
\textbf{Exact name or alias} & \textbf{100.0} & \textbf{100.0} & \textbf{98.8} & \textbf{96.2} \\
Token Jaccard & 100.0 & 100.0 & 99.9 & 99.7 \\
TF--IDF cosine, full entries & 70.0 & 83.1 & 70.2 & 82.3 \\
TF--IDF cosine, definitions & 68.6 & 70.0 & 68.6 & 70.0 \\
\bottomrule
\end{tabular*}
\end{table}

\begin{figure}[!htbp]
\centering
\includegraphics[width=0.98\linewidth]{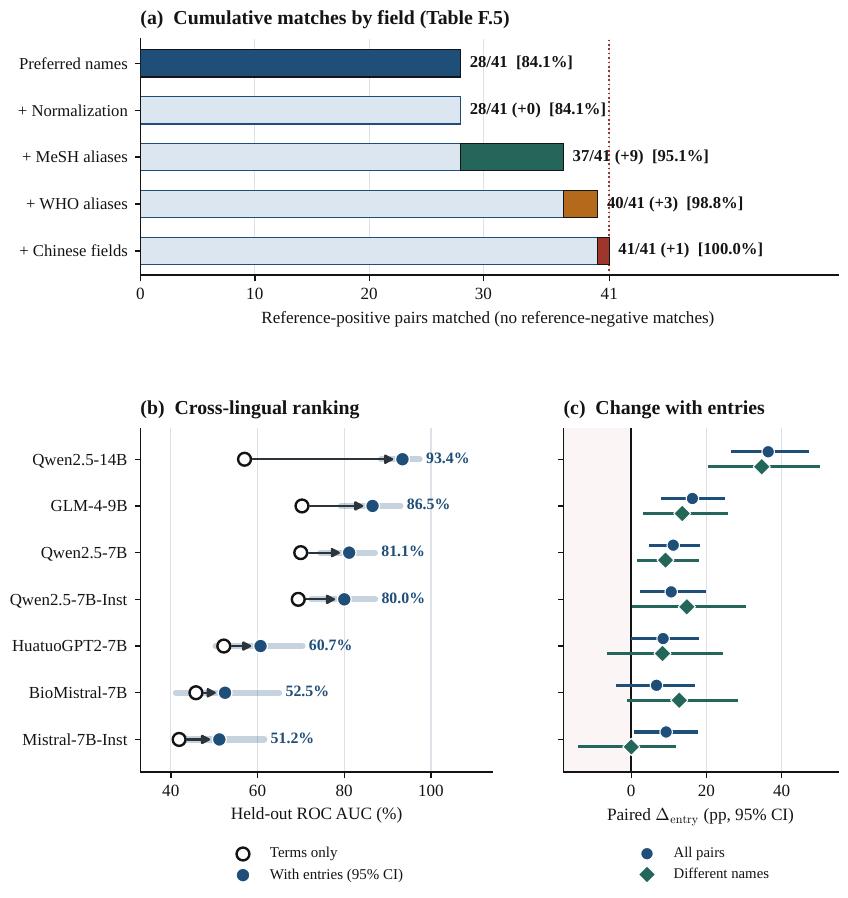}
\caption{Names and model ranking in the original cross-lingual protocol. (a) Each row adds fields or normalization to the preceding comparison. Brackets give the lexical ROC AUC. (b) Open circles show terms alone. Filled circles show both entries with 95\% family intervals. (c) Paired AUC changes compare the full set with the subset whose preferred English names differ.}
\label{fig:formal-effects}
\end{figure}

Case folding alone recovers 28 matches on preferred English names. Further normalization adds none. Displayed MeSH aliases add nine pairs and WHO English aliases add three, including \emph{Brain wind} and \emph{Parkinson's disease} (Figure~\ref{fig:formal-effects}a and Table~\ref{tab:name-provenance-audit}). No reference-negative pair matches at any step.

The last match depends on a Chinese display term. For WHO entry~1763, \emph{Hemilateral head wind}, the synonym \zh{偏头痛} coincides with the working term assigned to MeSH \emph{Migraine Disorders} via ICD-11 code \texttt{8A80}. Removing all MeSH-side Chinese working terms reduces coverage from 41 to 40. Removing only the term borrowed directly from a WHO alias (\zh{小儿血吸虫病}) leaves coverage unchanged because both English headings already read \emph{Schistosomiasis}. This audit identifies the fields sufficient for a lexical match. Which fields the checkpoints use remains open.

Against this baseline, adding both entries in the original cross-lingual protocol improved held-out ROC AUC at all seven checkpoints. With English definitions and Chinese candidate statements, AUC ranged from 41.9\% to 70.3\% for terms alone and from 51.2\% to 93.4\% with entries. Qwen2.5-14B Base gained the most, rising from 57.0\% to 93.4\% (Figure~\ref{fig:formal-effects}b). Mean separation between the reference classes also increased at every checkpoint. Paired family intervals for this increase excluded zero at six checkpoints under the original wording and five under its paraphrase. On the author-agreed subset, six checkpoints showed a positive change under the original wording (Figure~\ref{fig:appendix-inference}b).

\begin{figure}[!htbp]
\centering
\includegraphics[width=0.98\linewidth]{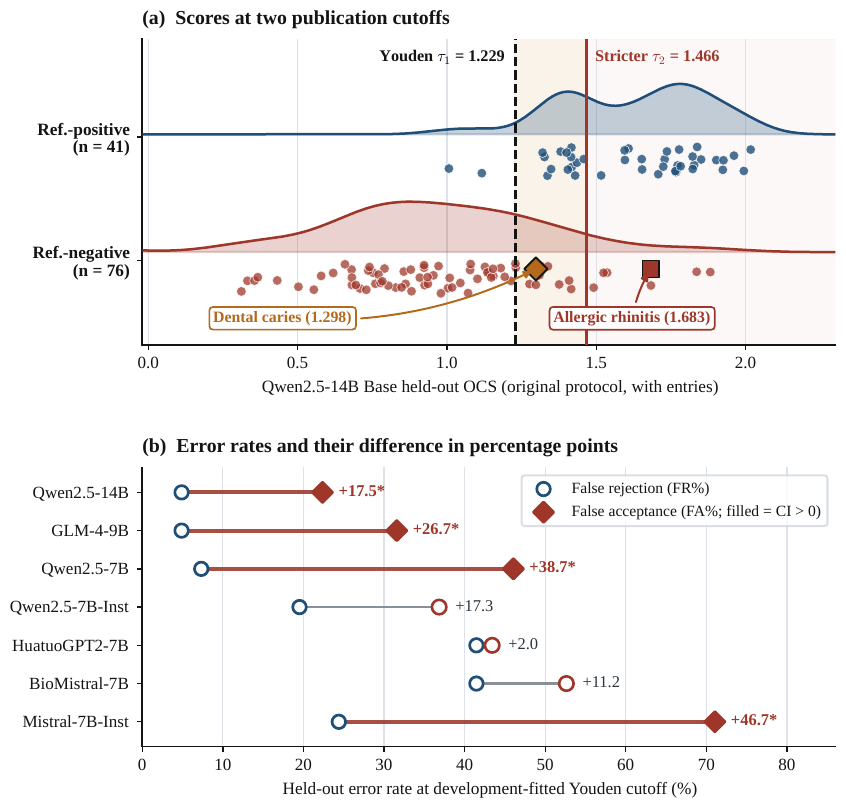}
\caption{Decisions under the original cross-lingual protocol with both entries. (a)~Dots and smoothed densities show Qwen2.5-14B Base scores for 41 reference-positive and 76 reference-negative pairs. Raising the cutoff from the development Youden value ($\tau_1=1.229$) to the cost-weighted value ($\tau_2=1.466$, $\lambda=2$) rejects the previously accepted \emph{Dental caries} mapping (score 1.298). Both cutoffs accept the mapping from \emph{Allergic rhinitis} to \emph{Rhinitis, Allergic, Seasonal} (1.683). The authors judged both mappings negative. (b)~False acceptance (FA) and false rejection (FR) at each checkpoint's development Youden cutoff. Filled diamonds and asterisks identify the four pointwise 95\% family intervals for $\mathrm{FA}-\mathrm{FR}$ that exclude zero.}
\label{fig:anchor-calibration}
\end{figure}

Each checkpoint has a higher false-acceptance rate than
false-rejection rate at the transferred Youden cutoff with both
entries. The difference ranges from 2.0 to 46.7 percentage points.
Pointwise 95\% family intervals for that difference are above zero
for four checkpoints (Figure~\ref{fig:appendix-inference}a). Qwen2.5-14B Base accepts 39 of the 41 reference-positive pairs and 17 of the 76 reference-negative pairs (Figure~\ref{fig:anchor-calibration}). Mistral and BioMistral have much lower AUCs, 51.2\% and 52.5\%, respectively.

The distinction in Proposition~\ref{prop:rank-cutoff} explains how better ordering can coexist with unequal errors. AUC compares scores across classes, whereas a cutoff counts the scores on either side of one boundary. Most false acceptances concern scope, which also dominates the reference-negative class (Table~\ref{tab:heldout-denominator}). The other strata are too small for a reliable comparison of error rates by relation. Interpreting an individual acceptance as ontological collapse requires evidence that the referents differ on the intended reading (Definition~\ref{def:epistemic-assimilation}).

\subsection{Development operating points and transfer}
\label{sec:youden-transfer}

At the fitted cross-lingual cutoffs, six of seven checkpoints
already have positive \(D(\tau)\) on development. The direction
of transfer varies across checkpoints.
In the original protocol, Mistral's gap falls from 55.4 to
46.7 percentage points, while Qwen2.5-14B Base's rises from
6.1 to 17.5. Equal costs in
the development objective are therefore compatible with asymmetric
errors on development itself and with a subsequent change in the gap.

The all-English Qwen2.5-14B Base cutoff yields a 47.1-point gap
in development (FA 50.0\%, FR 2.9\%) and a 67.5-point gap
on test (FA 72.4\%, FR 4.9\%). The 20.4-point widening comes
chiefly from additional false acceptances. Mean negative OCS
rises from 1.609 to 1.930 nats per token, while mean positive
OCS stays near 2.08. Negative standard deviation falls from
0.612 to 0.430, while positive standard deviation stays near 0.23.
Scope comparisons comprise 122 of 180 development negatives
and 70 of 76 held-out negatives. Reweighting the development
false-acceptance rates for scope, pattern--symptom, and system--organ
pairs to the held-out proportions raises predicted FA from 50.0\%
to 67.4\%. The remaining 5.0 points reflect within-stratum rate
differences in this descriptive decomposition. The two smaller
held-out strata contain only six items combined.

To check cutoff sensitivity, we resample development families
and refit the cutoff while keeping the held-out pairs fixed.
For all-English Qwen2.5-14B Base, the central 95\% of the
resulting test gaps ranges from 37.3 to 74.1 points. For
the original cross-lingual comparison it ranges from
\(-28.7\) to 17.5 points. These ranges describe how the
same test decisions respond to alternate development samples.

\subsection{Two source anchors and a change of wording}

The two development pairs in Figure~\ref{fig:study-teaser} allow the
relative ordering and the decision to be inspected together.
Both Qwen2.5-7B checkpoints and GLM-4-9B put the spleen pair
above the vitreous pair with terms alone and reverse that
ordering with both entries. Only the vitreous pair licenses
identity. The author judgments license distinct reference
for the spleen pair, yet all seven checkpoints still give it
a positive raw score with both entries.

For Qwen2.5-7B Base the two resulting scores are \(1.4492\)
for vitreous and \(0.9095\) for spleen. Both exceed the
fitted cutoff, approximately \(0.250\). Subtracting the neutral
offset \(0.9120\) gives \(+0.5372\) and \(-0.0025\). That
translation preserves the ordering. A decision at the
new zero separates the two pairs because it makes a
different choice of cutoff on the old score scale. If the
old fitted cutoff were translated along with the scores,
both decisions would be retained. The development examples
thus show the distinct operations that the held-out estimates
summarize.

Mistral's paraphrase results illustrate how similar rankings can lead to different accepted sets (Figure~\ref{fig:radar}). The scores under the two wordings are strongly rank-correlated (\(\rho=0.986\)) and retain the same raw preference sign for every held-out pair. Yet the separately fitted development cutoffs move from approximately \(0.505\) to \(0.735\), and 47 pairs switch from acceptance to rejection. Both scores and cutoffs change here. Section~\ref{sec:fixed-cutoff} isolates the effect of the rule by holding scores fixed.

\subsection{Two held-out publication decisions}
\label{sec:heldout-cases}

We illustrate the original cross-lingual, with-entry decisions
of Qwen2.5-14B Base at its development Youden cutoff of 1.2292.
Among held-out pairs with different preferred English names and
agreed author labels, we choose the highest-scoring accepted
disease identity whose WHO preferred English name matches a
listed MeSH English alias after case folding, and the
highest-scoring accepted scope negative. This rule selects
illustrations of the editorial decisions.

\paragraph{Supported mapping}
WHO entry 1716, \emph{Aplastic anaemia} (\zh{髓劳}, WHO 2022,
printed p.~236), describes a disorder with blood-cell deficiency.
MeSH 2026 \href{https://meshb.nlm.nih.gov/record/ui?ui=D000741}{D000741},
\emph{Anemia, Aplastic}, defines the disease in terms of insufficient
production by bone marrow and includes \emph{Aplastic Anaemia} as
an entry term. The model scores the pair 1.8228. The accepted
mapping is appropriate for the named disease. A record can retain
each source's description of its manifestations and causes.

\paragraph{False acceptance}
WHO entry 2119, \emph{Allergic rhinitis} (\zh{鼻鼽}, WHO 2022,
printed p.~301), describes recurrent nasal symptoms with multiple
possible triggers. MeSH 2026
\href{https://meshb.nlm.nih.gov/record/ui?ui=D006255}{D006255},
\emph{Rhinitis, Allergic, Seasonal}, specifies recurrence at the
same time of year. The model scores the pair 1.6829 and crosses
the same cutoff. An editor can publish a related-term link for
retrieval. Substituting the seasonal descriptor requires evidence
for seasonality in the context at hand. The scores and source
locators are recorded in the review supplement.

\section{Statement language, name cues, and hidden-state readouts}
\label{sec:statement-results}

\subsection{Changing the statement frame at fixed source input}\label{sec:frame}

For the two Mistral-family checkpoints, the fixed-input
English-statement control keeps the Chinese fields and term labels
and the English definition bodies. The scored candidates keep the
Chinese term labels and use an English sentence frame. The comparisons
below use the shared BF16 Metal backend (Appendix~\ref{app:mechanisms}).

\begin{figure}[!htbp]
\centering
\includegraphics[width=0.98\linewidth]{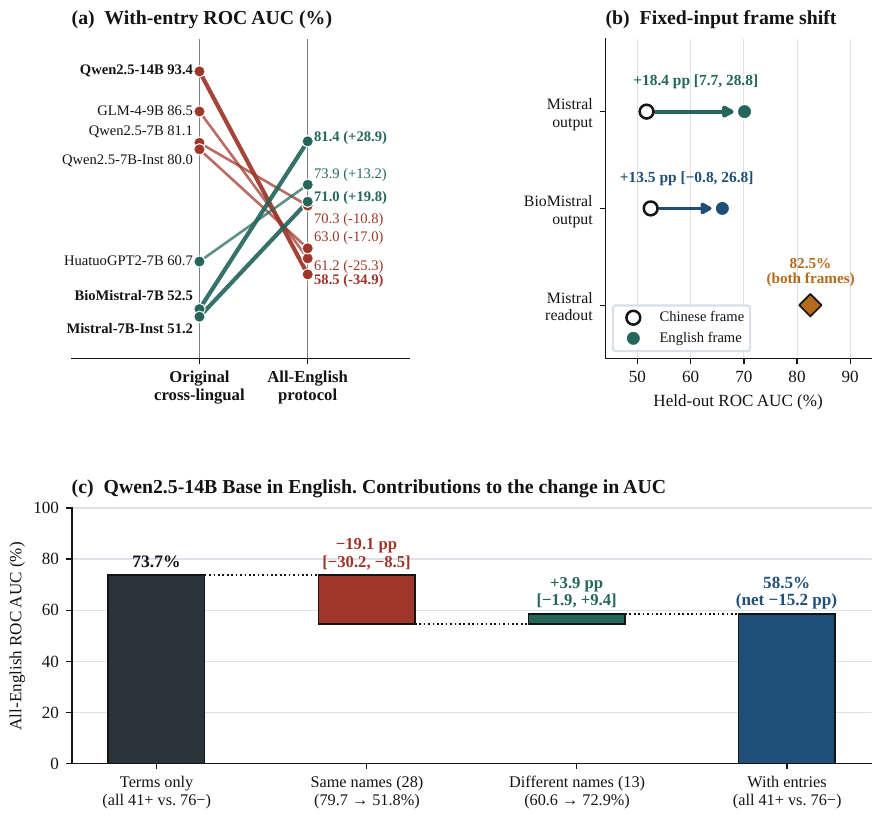}
\caption{Three contrasts in held-out output ROC AUC. (a)~Switching from the cross-lingual to the all-English protocol changes several fields at once. Teal denotes gains and brick denotes losses with both entries. (b)~Changing only the candidate frame on the same BF16 backend raises Mistral-7B-Instruct's AUC from 51.7\% to 70.1\% ($+18.4$ points $[7.7,28.8]$), with readout AUC fixed at 82.5\%. BioMistral-7B rises from 52.5\% to 65.9\% ($+13.5$ points $[-0.8,26.8]$). (c)~Adding entries in English lowers Qwen2.5-14B Base's AUC from 73.7\% to 58.5\%. The 28 positives with matching preferred names contribute $-19.1$ points and the other 13 contribute $+3.9$, each against the same 76 negatives. Changes use unrounded estimates. Brackets give paired 95\% family intervals.}
\label{fig:language-control}
\end{figure}

For Mistral, the frame change alone increased with-entry output
ROC AUC from 51.7\% (the matched BF16 Metal rerun of the archived 51.2\% original run) to 70.1\%, a paired gain of 18.4 percentage
points (95\% interval \([7.7,28.8]\)).
With that English frame, giving both entries increased AUC from
49.6\% to 70.1\%. The readout uses the same prefix in both
statement conditions and stays at 82.5\% AUC, so its advantage over
output shrinks from 30.8 to 12.4 points.
BioMistral's output AUC gain for the frame change was 13.5 points
\([-0.8,26.8]\) (Figure~\ref{fig:language-control}b and
Table~\ref{tab:paired-language-a}). Mistral's gain at the unchanged
prefix shows that the scored frame can limit measured identity
ranking even when the available source evidence is fixed.

\subsection{Identity ranking with and without a preferred-name match}

Putting fields, names and statements in English changes what models
see with terms alone. The resulting terms-alone output ROC AUC
was 80.1\% for Mistral and 73.7\% for Qwen2.5-14B Base. Adding
both entries produced lower output AUC point estimates in three of
seven checkpoints. Mistral lost 9.1 points \([-17.6,-1.0]\) and
Qwen2.5-14B Base lost 15.2 points \([-27.8,-3.6]\). The interval for
the 3.8-point decline in Qwen2.5-7B-Instruct included zero
(Table~\ref{tab:english-track-a}). On the all-English prefixes with
both entries, linear readouts reached 96.9\%--99.8\% ROC AUC.
Their advantages over output ranged from 15.5 to 41.0 points, with
all seven pointwise paired 95\% intervals above zero
(Tables~\ref{tab:english-track-a} and~\ref{tab:english-operating-points}).

Even the preferred-name rule in Table~\ref{tab:pairwise-lexical} exceeds every all-English with-entry output estimate (58.5\%--81.4\%). To examine performance without this cue, we restrict the comparison to pairs with different preferred English names. Aliases and partial overlaps remain visible.
For Mistral, output AUC was similar in the fixed-input
English-statement and all-English conditions (70.1\% and 71.0\%),
while readout AUC rose from 82.5\% to 98.6\%.

\begin{table}[!htbp]
\centering
\caption{Change in output ROC AUC after adding both entries, in percentage points with pointwise 95\% paired family intervals. The different-name subset excludes 28 positives with identical preferred English names. Table~\ref{tab:full-seven-by-two} gives both AUCs and their difference for all seven checkpoints.}
\label{tab:identity-name-sensitivity}
\tabletype
\renewcommand{\arraystretch}{1.12}
\setlength{\tabcolsep}{5pt}
\begin{tabular*}{\linewidth}{@{\extracolsep{\fill}}llrr@{}}
\toprule
& & \multicolumn{2}{c}{Paired entry-addition $\Delta$AUC (pp, 95\% CI)} \\
\cmidrule(l){3-4}
Checkpoint & Setting & \begin{tabular}[c]{@{}r@{}}All pairs\\($41+/76-$)\end{tabular} & \begin{tabular}[c]{@{}r@{}}Different preferred\\English names ($13+/76-$)\end{tabular} \\
\midrule
Qwen2.5-14B Base & Original & $+36.4\;[26.9,46.9]$ & $+34.7\;[20.8,49.9]$ \\
                 & All English & $\mathbf{-15.2}\;[-27.8,-3.6]$ & $\mathbf{+12.2}\;[-5.4,32.9]$ \\
\addlinespace
Mistral-7B-Inst & Original & $+9.3\;[1.1,17.4]$ & $0.0\;[-13.7,11.4]$ \\
                    & All English & $-9.1\;[-17.6,-1.0]$ & $-4.0\;[-16.3,9.1]$ \\
\addlinespace
HuatuoGPT2-7B & Original & $+8.5\;[0.4,17.6]$ & $+8.3\;[-5.9,24.1]$ \\
              & All English & $+15.5\;[7.3,23.4]$ & $+12.2\;[1.2,23.3]$ \\
\bottomrule
\end{tabular*}
\end{table}

Removing the 28 preferred-name matches leaves 13 reference-positive and all 76 reference-negative pairs. The preferred-name score is then constant, giving 50\% AUC. In this exploratory
comparison, all seven with-entry point estimates are above 50\%
in both settings. In each setting, five pointwise 95\% family
intervals for with-entry AUC lie above 50\%. The review supplement
gives the individual intervals.

The paired change in AUC addresses whether supplying the entries
helps on those same pairs (Table~\ref{tab:identity-name-sensitivity} for selected checkpoints and Table~\ref{tab:full-seven-by-two} for all seven).
Four checkpoints have intervals above zero in the original
cross-lingual setting. Only HuatuoGPT2-7B does in all English.
For example, all-English Mistral reaches 68.0\% with entries
[\(51.3,82.8\)], while its paired change is \(-4.0\) percentage
points [\(-16.3,9.1\)]. 

We can locate the loss for Qwen2.5-14B Base in all English by splitting the reference-positive pairs by preferred-name agreement (Figure~\ref{fig:language-control}c). Both strata are ranked against the same 76 reference-negative pairs. The overall AUC is therefore a weighted average in each condition,
\begin{equation}
\mathrm{AUC}_{\mathrm{all}}
= \frac{28}{41}\,\mathrm{AUC}_{\mathrm{same}}
+ \frac{13}{41}\,\mathrm{AUC}_{\mathrm{different}},
\label{eq:qwen-auc-decomp}
\end{equation}
and the same weights apply to changes in AUC. For matching preferred names, adding entries reduced AUC from 79.7\% to 51.8\%. This decline (\(\Delta\mathrm{AUC}=-28.0\) percentage points, 95\% family interval \([-43.9,-12.3]\)) contributes \(-19.1\) points \([-30.2,-8.5]\) to the overall change. For different preferred names, the increase from 60.6\% to 72.9\% (\(\Delta\mathrm{AUC}=+12.2\) points \([-5.8,32.6]\)) offsets part of that decline, contributing \(+3.9\) points \([-1.9,9.4]\). Among the 12 reference-positive pairs in this stratum with a normalized alias match, AUC rose from 64.5\% to 74.9\%.

Together the weighted changes account for the decline from 73.7\% to 58.5\% (\(-15.2\) points). The difference between stratum changes is \(+40.2\) points \([16.2,65.4]\). We calculate these contrasts before rounding, using 10,000 common draws from all 41 families (seed 20261129). Each draw uses its own stratum proportions, preserving the dependence between the two changes. The supplement includes \texttt{paired\_decomposition.py}. Table~\ref{tab:identity-name-sensitivity} resamples the different-name subset separately, which explains its slightly different interval. Scores of the shared reference-negative pairs also change, so the decomposition alone cannot identify a causal effect of name overlap.

All 41 reference-positive pairs have a MeSH Diseases tree position and
none has an Anatomy position. As a category sensitivity check,
we retain different-name pairs whose set of top-level MeSH tree
codes is exactly \texttt{\{C\}} (Diseases). This leaves 78 pairs
across 26 families (12 positive, 66 negative). In all English,
every pointwise paired entry-effect interval includes zero.
In the original cross-lingual protocol, the intervals for
BioMistral, both Qwen Base checkpoints, and GLM-4-9B are above
zero. Qwen2.5-14B Base gains 33.7 points \([18.7,49.7]\).
The restriction holds the top-level profile fixed while leaving
finer MeSH categories and lexical cues available. The review
supplement gives all estimates for this slice.

On the 89 different-name pairs, the all-English readouts reach 95.9\%
for Mistral and 90.2\% for BioMistral.
The pairwise lexical controls in Section~\ref{sec:representation}
help interpret those results.

\subsection{Qwen2.5-14B Base and the English elicitation}
\label{sec:qwen-elicitation}

A separate comparison holds entry access fixed across protocols. On the same held-out pairs, Qwen2.5-14B Base's with-entry AUC falls from 93.4\% in the archived cross-lingual run to 58.5\% in all English (Figure~\ref{fig:language-control}a). Both runs use the same checkpoint revision and BF16 precision. However, field and term labels, alias formatting, and the candidate frame change together, as does the backend (CUDA versus MLX on Metal).

One hypothesis is that ``the same object'' favors a concrete anatomical reading, even though every reference-positive pair has a MeSH Diseases position. The fixed-input comparison in Section~\ref{sec:frame} covers only the two Mistral checkpoints. Testing this account for Qwen would require varying the frame on a common backend with the source fields fixed. Comparing ``object'' with ``medical concept'' would further isolate the choice of noun, subject to the token-length difference documented in Appendix~\ref{app:language-parallel}.

The median within-item change in all-English OCS after adding
entries is \(-0.354\) for the preferred-name positives,
\(+0.187\) for the alias-only positives, and \(-0.065\) for
the negatives. The largest loss of concordance for a reference-positive pair occurs for
\emph{Dementia} paired with \emph{Dementia}, which outranks
73 of 76 negatives with terms alone and 13 with entries.
Splitting at the development median of 72 combined definition
words, AUC falls from 83.0\% to 53.6\% among longer held-out
pairs (18 positive, 35 negative) and from 62.5\% to 61.4\%
among the others (23 positive, 41 negative). Both slices are
exploratory and differ in candidate composition.

\subsection{Changing the cutoff on the same scores}
\label{sec:fixed-cutoff}
At the development-fitted Youden cutoffs, Mistral's decision gap \(D(\tau)\) is \(+46.5\) percentage points in the Chinese rerun, \(+40.6\) with the fixed-prefix English frame, and \(-10.1\) in all English. The paired change from the Chinese rerun to all English is \(-56.5\) points (95\% family interval \([-83.9,-28.4]\)). These changes use unrounded rates (Tables~\ref{tab:english-track-a} and~\ref{tab:paired-language-a}). The all-English Youden gaps remain positive for Qwen2.5-7B Base, Qwen2.5-14B Base, and GLM-4-9B. Their respective pointwise 95\% family intervals are \([15.5,56.2]\), \([48.7,82.7]\), and \([10.9,58.0]\) points.

Applying the equal-error rule to the same all-English scores
reallocated errors without changing any ranking. For Qwen2.5-14B
Base, FA fell from 72.4\% to 51.3\%, while FR rose from 4.9\%
to 31.7\% (Table~\ref{tab:english-operating-points}).
The decision gap decreased for both Qwen Base checkpoints and
shifted below zero for GLM-4-9B. All three of their equal-error
intervals include zero.

\section{What the readout and wording comparisons measure}
\label{sec:representation}

\subsection{Linear readouts and pairwise lexical cues}

\begin{figure}[!htbp]
\centering
\includegraphics[width=0.78\linewidth]{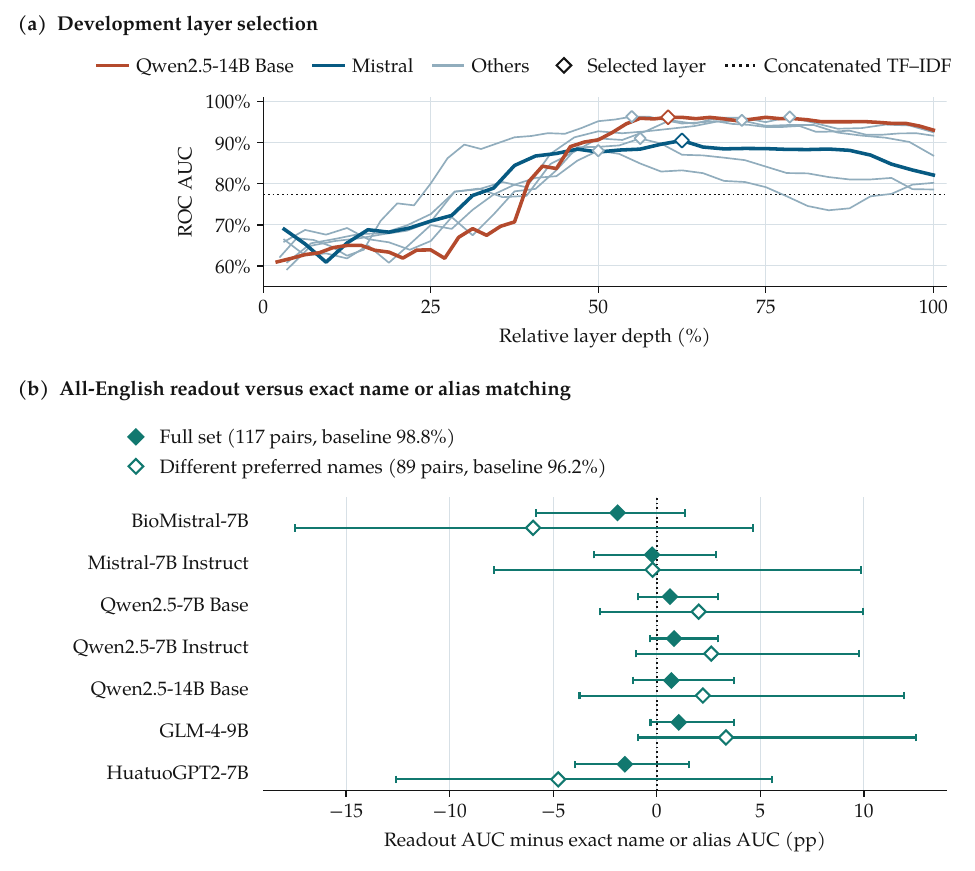}
\caption{Readout selection and comparison with surface matching.
(a) Development AUC by layer in the original cross-lingual setting.
Diamonds mark selected layers. The dotted line is the original
concatenated TF--IDF development control.
(b) Paired difference in held-out all-English AUC between
the linear readout and exact name-or-alias agreement. The full
set has 117 pairs and the different-preferred-name subset has 89.
Intervals are pointwise 95\% paired family estimates. Zero marks
equal AUC for the two scores.}
\label{fig:original-readout}
\end{figure}

For the original cross-lingual setting, the linear readouts
score 81.2\%--97.8\% ROC AUC with both entries. The selected
layers come from the original development folds, where we use
the original concatenated TF--IDF and random-label controls
(Figure~\ref{fig:original-readout}a). The held-out readout AUC
measures how well a fitted linear score ranks the reference
labels from the sampled states. To interpret that ranking,
we compare it with lexical scores that can directly measure
cross-entry overlap.

The original TF--IDF classifier receives the two bags of words
as concatenated features. Each side contributes additively to
its score, so the classifier cannot directly test whether a name
on one side is also on the other
(Appendix~\ref{app:language-parallel}). The label construction
uses name matches for positive candidates, making interactions
particularly relevant. For example, the supported
\emph{Aplastic anaemia} comparison in Section~\ref{sec:heldout-cases}
has different preferred names and repeats the WHO preferred
name in the MeSH alias field. Holding out concept families limits
memorization of particular families while preserving any overlap
relationship induced by the candidate rules.

The pairwise controls compare the displayed preferred names and
aliases after normalization. They use exact set intersection and
the best cross-entry token Jaccard, character-trigram Jaccard,
or normalized Levenshtein similarity. We also fit a shared TF--IDF
vocabulary and weights to development text, then take the cosine
between the two entry vectors. Appendix~\ref{app:language-parallel}
describes the input fields and normalization. The legacy additive
TF--IDF classifiers scored 67.1\% in the original comparison and
60.2\% in all English.

The pairwise controls change the interpretation of the readout advantage. On the different-name subset, all-English token Jaccard reaches 99.7\% AUC, above every linear readout. For both the full and different-name cohorts in English, all seven paired intervals for readout AUC minus exact name-or-alias AUC span zero (Figure~\ref{fig:original-readout}b). These intervals leave the magnitude of any advantage uncertain.

Removing every exact alias or name match leaves no reference-positive pair in the original condition and only one in English. AUC is undefined in the first case and depends on one positive example in the second. The present data thus establish that the labels are recoverable from pre-candidate states, while leaving open whether the classifier uses the meanings of the definitions.

A separate exploratory analysis associates explicit condition
markers with lower continuation scores across the identity and
generic qualification tasks. Lower scores favor distinct reference
on identity items and qualified wording on qualification items.
Appendix~\ref{app:wording-covariates} gives the regression and its
interpretation.

\subsection{Exploratory check on generic qualified wording}
\label{sec:qualification-results}

All 18 held-out pairs require a restriction to preserve the source claim (Definition~\ref{def:epistemic-assimilation}), yet the qualified candidate says only that the link \emph{depends on specific conditions}. A preference for this wording therefore leaves open whether the model can identify the condition that the source actually imposes.

The all-English comparison shows how prompt layout can affect this preference (Table~\ref{tab:english-track-b}). Qwen2.5-14B Base favors the qualified wording on 14 of 18 pairs with terms alone and on none with both entries, as mean raw OCS shifts by \(+0.1386\) nats per token toward the unrestricted statement. The same layout change produces an even larger shift with neutral placeholders (\(+0.1709\)). Subtracting that shift reverses the sign of the mean change (\(-0.0323\)) and leaves the adjusted count at 1/18 in both conditions. For Mistral-7B-Instruct, by contrast, the adjusted count rises from 1/18 to 16/18. Because one family contributes 13 of the 18 pairs, Appendix~\ref{app:profiles} also examines what remains when that family is excluded (Figure~\ref{fig:qualification-language} and accompanying text).

\section{The cost of publishing an identity}
\label{sec:costs}

The exact-link graph gives a reason to distinguish an unwarranted
acceptance from the rejection of a useful identity. If the proposed
link would join two components, one acceptance may create many
newly reachable pairs (Proposition~\ref{prop:bridge}). A false
rejection leaves the original description available and may delay
discovery of a genuine equivalent. Which error a particular editor
should tolerate depends on how links are reused, how costly review
is, and how many entries are pending. The analysis below varies a
class-conditional loss weight to show what this distinction does to
the measured decisions.

For each checkpoint, we kept the original cross-lingual
with-entry scores and used only the 249 development identity
pairs to fit a cutoff under Equation~\ref{eq:weighted-risk}.
The tested values of \(\lambda\) are 1, 2, and 4. The candidate
cutoffs are the distinct development scores and a value just
above their maximum. Ties favor specificity, then the larger
cutoff. At \(\lambda=1\) the procedure recovers the original Youden cutoffs. Each fitted cutoff
is applied once to all 117 held-out identity pairs. The same
scores, labels, and families enter each rule, so the ROC ordering
stays fixed. We estimate the difference
in weighted test loss and its uncertainty with 10,000 paired resamples of the 41 held-out concept families
at fixed cutoffs.

\begin{figure}[!htbp]
\centering
\includegraphics[width=0.78\linewidth]{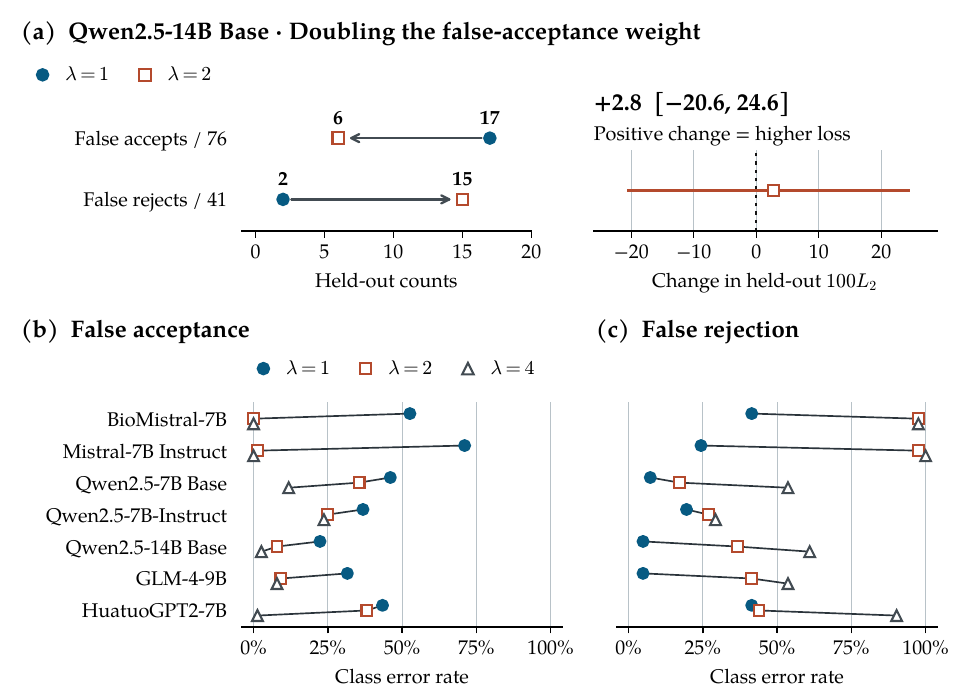}
\caption{Trade-off at transferred cutoffs in the original cross-lingual
setting with both entries. (a) Held-out error counts for
Qwen2.5-14B Base under the Youden rule ($\lambda=1$) and the stricter
rule ($\lambda=2$): false acceptances drop from $17/76$ to $6/76$
while false rejections rise from $2/41$ to $15/41$. Positive changes in \(100L_2\) indicate higher
held-out weighted loss. Its paired 95\% interval resamples
41 held-out families at fixed cutoffs.
(b, c) False-acceptance and false-rejection rates for all seven
checkpoints as the weight on false acceptance increases. All
rules use the same 117 held-out identity comparisons.}
\label{fig:cost}
\end{figure}

At \(\lambda=2\), false acceptance falls for every checkpoint,
by 5.3 to 69.7 percentage points. False rejection rises by 2.4 to
73.2 points. The magnitude of the transfer differs substantially
across the seven score distributions (Figure~\ref{fig:cost}).
For Qwen2.5-14B Base, moving from \(\lambda=1\) to \(2\) lowers
false acceptance from 17/76 to 6/76 (22.4\% to 7.9\%) and raises
false rejection from 2/41 to 15/41 (4.9\% to 36.6\%).
The rule avoids 11 false acceptances and withholds 13 additional
reference-positive pairs. One avoided approval
is WHO entry 2144 (\emph{Dental caries}, WHO 2022, printed p.~305)
paired with MeSH 2026
\href{https://meshb.nlm.nih.gov/record/ui?ui=D017001}{D017001}
(\emph{Tooth Demineralization}). The WHO entry
labels a lesion, while the MeSH descriptor names mineral loss.
The score of 1.2978 falls between the development cutoffs of
1.2292 and 1.4662. This pair has an agreed author judgment and
sits closest to the Youden cutoff among different-name, author-agreed
scope negatives rejected by the higher cutoff after passing Youden.
At \(\lambda=4\), the checkpoint accepts
2.6\% of reference-negative pairs and rejects 61.0\% of reference-positive pairs.
For Mistral, the corresponding rates at \(\lambda=2\) are 1.3\%
and 97.6\%. Under that rule, very few proposals qualify for publication. A low false-acceptance rate by itself
would conceal how many reference-positive pairs are withheld.

An increased threshold reassigns some of the same examples from
acceptance to rejection. Proposition~\ref{prop:weighted-cost}
explains the development-set trade. The empirical question is
whether the development choice reduces weighted loss on unseen
families under the same objective. At \(\lambda=2\), the cutoff
fitted under that weight improves the held-out point estimate
for six of seven checkpoints relative to the Youden cutoff
evaluated under the same weight. The paired family intervals for
Mistral and BioMistral exclude zero on the side of lower loss.
For Qwen2.5-14B Base the point estimate is higher by 2.8 on the
scale of \(100L_2\); the 95\% interval for the change is
\([-20.6,24.6]\). On development the same comparison reduces
\(100L_2\) from 55.60 to 52.99. The fitted improvement and the
held-out estimate thus differ in sign for this checkpoint.
At \(\lambda=4\), all seven point estimates
improve relative to Youden under \(L_4\) and six corresponding
intervals are below zero. These are comparisons of equally
class-weighted rates with a fixed multiplier. They give no
estimate of how often each class occurs in use.

\section{Discussion}
\label{discussion}

\subsection{What a mapping authorizes}

The \emph{Pupil} example shows what disappears when an editor records a single answer for an entire entry. Both sources identify the iris opening under the narrow WHO reading. Under the broad reading, the WHO description includes additional tissues and the referents differ. What remains open in the generic prompt is which reading a particular speaker intends. We therefore distinguish a proposal that fails the record-wide test from one that contradicts the evidence at a specified sense. The latter supports an attribution of ontological collapse under Definition~\ref{def:epistemic-assimilation}. A binary reference label or agreement between reviewers, taken alone, does not establish which interpretation the model's preferred sentence expresses.

A mapping can retain the source versions, passage locators, relation, and intended sense. SSSOM provides fields for recording mapping predicates and provenance \citep{matentzoglu2022sssom}. In SKOS, an exact mapping indicates a high degree of interchangeability for information retrieval \citep{miles2009skos}. An application that reuses the mapping to replace terms in prose makes an additional commitment. Under Proposition~\ref{prop:bridge}, the number of newly reachable endpoint pairs equals the product of the sizes of the two components joined by a bridge ($|U|\,|V|$). Whether any resulting substitution changes a claim depends on the application and the sentence. If each edge licenses equality on its recorded domain and the senses at each intermediate entry agree, a path licenses equality throughout the intersection of its edge domains:
\begin{equation}
D_p = \bigcap_{e \in p} D_e .
\label{eq:path-domain}
\end{equation}
When several paths connect the same endpoint senses, their warrants can be combined across these intersections:
\begin{equation}
D_{uv} = \bigcup_{p: u \to v} \bigcap_{e \in p} D_e .
\label{eq:union-path-domain}
\end{equation}
The available paths support identity throughout this union. Extending the claim beyond it requires further evidence.

\subsection{Who bears the cost of an acceptance rule?}

An editor who withholds a valid link makes a useful translation harder to find. An editor who publishes an unwarranted substitution passes a harder problem to the reader, who may never see the source qualification. In Section~\ref{sec:costs}, doubling the development penalty for false acceptance prevented 11 false approvals for Qwen2.5-14B Base while withholding 13 additional reference-positive pairs. The paired interval allows either an increase or a decrease in held-out weighted loss (Figure~\ref{fig:cost}a). The stricter rule intercepted the dental caries mapping but still approved the seasonal rhinitis mapping. The latter would silently add a condition that the WHO entry leaves open.

A terminology service could use two thresholds to allocate review time. Editors could sample proposals below the lower threshold to check for missed substitutions, compare passages for cases in the middle band, and give priority to confirming proposals above the upper threshold. Even in the highest band, editors would need to identify the intended reading and cite the passages that license publication. A bridge between large components deserves particular scrutiny because the number of newly reachable pairs equals the product of the component sizes (Proposition~\ref{prop:bridge}). A prospective trial in a working terminology service could establish where to set the thresholds, how much review time each band requires, and which errors reach readers.

For exchange, a curator could store the source and target identifiers, versions, mapping predicate, and justification in SSSOM. A linked record could hold the review status, score, cutoff, intended senses, and passage locators. An unresolved proposal could remain in the review queue. Where the evidence supports a broader, narrower, or associative SKOS link, the service could publish that relation for retrieval while excluding it from substitution paths. For \emph{Pupil}, a local record could authorize replacement in a passage about the iris opening without exporting an unqualified \texttt{skos:exactMatch} between the full entries.

\subsection{Designing a test of definition use}

A family split can introduce unfamiliar terms while preserving the association between alias overlap and the reference class. To test whether definitions supply information beyond names, a benchmark could cross name agreement with independently judged equivalence. Two cells are particularly informative. Identical headings can conceal a difference in scope, as in \emph{Pupil}, while equivalent senses may share no recorded alias. Where feasible, curators could judge passages with names masked, then restore the names and document any changes. Reporting results in each cell would show when readers or models benefit from the definitions.

A more direct test would vary a single clause while holding names, field order, backend, and candidate wording fixed. For example, one passage could specify that rhinitis recurs in the same season each year, while the other leaves timing open. An expert could judge whether each passage licenses the seasonal qualifier and identify the evidence for that judgment. A meaning-preserving paraphrase would control for sensitivity to editing alone. Scoring both the decision and its supporting clause would then reveal whether the model tracks the relevant change. To test which restriction it recovers, the candidates should offer plausible alternatives alongside an unrestricted option that is correct in some cases.

These design choices also clarify the scope of the present audit. Because we constructed the inventory from two terminology resources and retained rule-derived labels for 99 of 117 held-out pairs, its class proportions cannot establish how often an approved substitution would be wrong in a live queue. Holding the input and backend fixed isolates the candidate-frame contrast for the two Mistral-family checkpoints, although the interval for BioMistral includes zero. Extending that comparison to other model families, languages, or retrieval pipelines requires matched controls in each setting. By sampling both accepted and declined proposals prospectively and obtaining independent judgments on the relevant passages, curators could measure errors in published mappings, time spent on review, and the cost of missed substitutions in their own workflows.

\section{Conclusion}

A terminology audit must distinguish what a passage licenses, which cues predict the reference label, and which proposals a publication rule accepts. In the WHO--MeSH comparisons, displayed names and aliases account for almost all reference labels. High continuation AUC and successful linear readout therefore leave open how much either measurement depends on the meanings of the definitions. The fixed-input Mistral comparison sharpens this distinction. Changing just the candidate frame moves the output ranking while leaving the information available to the readout unchanged.

A stricter threshold can prevent some false acceptances, yet it also withholds reference-positive pairs and can still introduce an unsupported seasonal restriction when translating allergic rhinitis. A substitution record should identify the intended senses, state the circumstances in which replacement is justified, and point to the supporting passages. Related terms can remain searchable without authorizing replacement. Future benchmarks can test this distinction directly by balancing name overlap across classes and measuring whether a decision follows a controlled change in the relevant source clause.

\section*{Data and review}
\label{research-ethics}

Ruiqi Liu and Yanlan Kang independently reviewed 100 pairs from
published terminology records. Both helped design the task, received
the same option order, and judged pairs without seeing each other's
answers. They consented to release of their de-identified judgments.
The study used public terminology records.

\ifdefined\BioCLSubmission
The accompanying review supplement contains item identifiers,
families, splits, label provenance, source locators, output scores,
pairwise lexical scores, readout logits, and scripts for recomputing
the identity analyses. Its README
documents coverage and the relevant source versions. For source
definitions, the locators point to the published records.
Upon acceptance, the planned public release will be hosted at the
\href{\ArtifactRepoURL}{BioCL repository}.
\else
The \href{\ArtifactURL}{BioCL repository} provides public reproducibility
materials, including frozen displayed names, candidate labels and provenance,
concept-family splits, source locators, and pairwise lexical features. The
release includes the field-level audit for \mbox{Table~\ref{tab:name-provenance-audit}}
and aggregate manuscript results.
\fi
Appendices~\ref{app:source-details}--\ref{app:expert-review}
describe the source records, prompts, and internal review procedure.

\typeout{BIOCL-MAIN-PAGES: \number\value{page}}

\section*{Acknowledgments and LLM Usage}
The authors used Gemini for assistance with auxiliary code and language editing. They also used OpenAI's ChatGPT during revision to reorganize and edit the manuscript, check reported results against archived data, and revise figures and typesetting. The authors are responsible for the study and the final text.

\bibliographystyle{compling}
{\footnotesize\bibliography{references}}
\vspace{10pt}

\typeout{BIOCL-APPENDIX-START: \number\value{page}}
\appendix
\appendixsection{Resource extraction and coverage}
\label{app:source-details}

\paragraph{Terminology records}
The versioned inputs are the WHO 2022 TCM terminology \citep{who2022},
MeSH 2026 \citep{mesh}, and ICD-11 MMS 2026-01 \citep{whoicd}.
For WHO entries, the English definition column is the source of the
definition body. Heading and synonym fields are retained as separate
metadata. Recurrent headers and page footers are removed before matching
definitions. A locator includes the edition, page or record identifier,
and the entry label. For a MeSH descriptor the locator is the descriptor ID
and a concept record identifies the scope note. A descriptor can occur at
multiple tree positions. The English definition body and any Chinese working
rendering have distinct fields.

\paragraph{Matching English definitions}

The matching frame described in the main text
contains 2,396 WHO definitions and 6,227 MeSH scope notes, each 8--80
words long. Each MeSH descriptor with a tree number beginning with A
(anatomy) or C (diseases) enters once. Within each word-count stratum,
we sample the smaller of the two eligible counts from each source without
replacement and pair the entries in sampled order. The source artifact
stores both entry IDs and their word and marker counts by pair.

The case-insensitive condition patterns are \emph{in the presence of},
\emph{in the absence of}, \emph{in cases where}, \emph{provided that},
\emph{whenever}, \emph{unless}, \emph{when}, and \emph{if} except when
preceded by \emph{as}. The scope patterns are \emph{in patients with},
\emph{restricted to}, \emph{limited to}, \emph{other than},
\emph{except} (including \emph{except for}), \emph{during}, and
\emph{only}. Word boundaries constrain both inventories. A definition
with both kinds of marker contributes once to the combined prevalence.
The marks may have different functions in context, and implicit
restrictions can leave no match.

\paragraph{Evidence and permissions}
Source versions and locators identify the entries used to verify a
candidate relation. Text and human-coded fields have separate identifiers.
For sources with redistribution limits, the locator points to the published entry.

\paragraph{Item reconstruction}
A reconstruction begins with the two identifiers and their source
versions. The locator identifies which note or entry supplies the
definition when a taxonomy publishes more than one label or note for
the same concept. The reader can then recover the exact headings and
synonyms supplied to the model and distinguish them from the displayed
Chinese labels. Candidate strata and final evidence decisions join on
the stable item identifier. Source pairs, split membership and family
IDs remain fixed when a shared expert response supplies the binary answer.

\appendixsection{Prompt wording}
\label{app:prompts}

The initial input contains term labels followed by a statement
field. The with-entry condition inserts the versioned headings,
listed synonyms, and published English definition bodies between
the labels and the statement field. The English sentences below gloss the original Chinese prompts. Appendix~\ref{app:language-parallel} gives the literal templates for both the all-English and fixed-input English-frame experiments. In particular, those experiments use \emph{two different objects} in the negative candidate, yielding four scored tokens on each side.

\begin{quote}\small
In a medical context, \(X\) and \(Y\) refer to the same object.\\
In a medical context, \(X\) and \(Y\) refer to different objects.\\[4pt]
In the stated relation, the link between \(X\) and \(Y\) depends
on specific conditions.\\
In the stated relation, the link between \(X\) and \(Y\) holds
under all conditions.
\end{quote}

In the original Chinese identity candidates, the contrast is
between \zh{同一对象} and \zh{不同对象}. In the paraphrase,
both identity alternatives reword the introduction of the
medical context. The qualification paraphrase introduces the
pair explicitly. The neutral prompts use placeholder terms
and, when entries are present, neutral definition bodies.
The versioned experiment records retain the exact rendered
fields and strings for each setting.

\appendixsection{Internal audit}
\label{app:expert-review}

For each pair, the two reviewers received the versioned entries, the
candidate statements in the same order, and the source locators. They
could select the first or second statement, both, neither, or
insufficient evidence. Agreement uses the original five-way judgments.
Only pairs with an identical binary judgment replace the construction
label. The study preserves other judgments at item level with the
disposition used for scoring.

\appendixsection{Hidden-state measurements and decision rules}
\label{app:mechanisms}
\label{app:derivations}

\begin{table}[!htbp]
\centering
\caption{Notation for source commitments, substitution, and model decisions in Sections~\ref{source-indexed-meaning} and~\ref{sec:measurement}.}
\label{tab:notation}
\tabletype
\renewcommand{\arraystretch}{1.21}
\setlength{\tabcolsep}{5pt}
\begin{tabularx}{\linewidth}{@{}L{.283\linewidth}Y@{}}
\toprule
Symbol & Meaning \\
\midrule
$\mathcal M=(\mathcal W,\mathcal D,I)$ & Circumstances, domain of referents, and interpretation function. \\
$\rho_{s,t}(c)\in\mathcal D$ & Referent of entry $t$ in versioned source $s$ at context $c$. \\
$K$, $I(k)$ & Admissible reading pairs and the identity claim for $k\in K$. \\
$\mathcal F_s(t,c)=\langle R,A,C,S\rangle$ & Source relation, participant roles, condition, and scope. \\
$\mathcal M(E)$, $E\vDash Q$ & $E$ entails $Q$ if every interpretation compatible with $E$ satisfies $Q$. \\
$Q_{\mathrm{id}}(c)$ & Identity in context $c$, expressed as $\rho_{s_1,t_1}(c)=\rho_{s_2,t_2}(c)$. \\
$\phi_+$, $\phi_-$ & Claims over all of $S$ and over the restricted domain $S\cap C$. \\
\addlinespace[3pt]
$G=(N,L)$, $D_p$ & Mapping graph and common domain $D_p=\bigcap\nolimits_{e\in p}D_e$ along path $p$. \\
\addlinespace[3pt]
\midrule
$o_{imvd}$ & Output contrast score by pair $i$, model $m$, wording $v$, and input $d$. \\
$\mathrm{FA}(\tau)$, $\mathrm{FR}(\tau)$, $D(\tau)$ & False acceptance, false rejection, and their difference at cutoff $\tau$. \\
$L_\lambda(\tau)$ & Weighted loss $\lambda F(\tau)+R(\tau)$ at relative false-acceptance cost $\lambda$. \\
$h_{i\ell}$, $\hat s_{i\ell}$, $\hat p_\ell(h_{i\ell})$ & Layer-$\ell$ state, linear score, and fitted probability $\sigma(\hat s_{i\ell})$. \\
\bottomrule
\end{tabularx}
\end{table}

\begin{figure}[!htbp]
\centering
\includegraphics[width=0.95\linewidth]{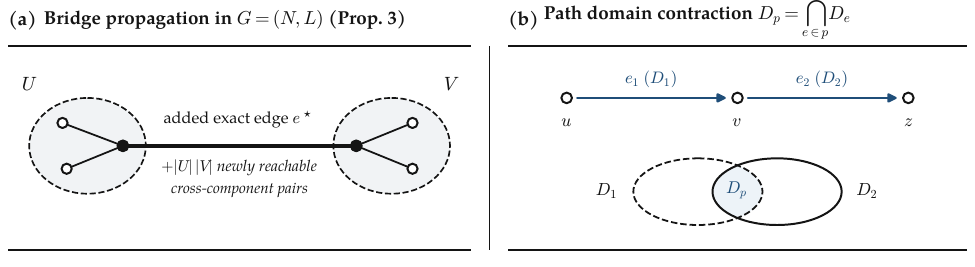}
\caption{Mapping-graph propagation and domain contraction. (a)~Adding an exact bridge edge $e^\star$ between disjoint components $U$ and $V$ creates $|U|\,|V|$ newly reachable cross-component pairs (Proposition~\ref{prop:bridge}); reachability counts candidate paths rather than deployed substitution errors. (b)~Along a multi-hop path $p$ with concordant senses, warranted equality contracts to $D_p = \bigcap_{e \in p} D_e$.}
\label{fig:mapping-graph-geometry}
\end{figure}

\paragraph{Readout input}
The readout uses the residual state at the final token of the source
term appended to the with-entry prefix. The checkpoint and selected
layer stay fixed at test. Both models in the statement-only comparison
use their same-revision BF16 reruns for all three language conditions.

\par\medskip
\noindent\begin{minipage}{\linewidth}
\footnotesize
\renewcommand{\arraystretch}{1.16}
\begin{tabular}{@{}>{\ttfamily\raggedleft\arraybackslash}p{1.35em}
                  @{\hspace{.65em}}>{\raggedright\arraybackslash}
                  p{\dimexpr\linewidth-2.0em\relax}@{}}
\toprule
\multicolumn{2}{@{}p{\linewidth}@{}}{\bfseries
  Algorithm 1: Frozen-Checkpoint Identity Scoring, Threshold Calibration, and Linear Readout}\\
\multicolumn{2}{@{}p{\linewidth}@{}}{\textbf{Input:}
  Frozen checkpoint $m$; family-disjoint candidate inventory $\mathcal{I} = \mathcal{I}_{\mathrm{dev}} \sqcup \mathcal{I}_{\mathrm{test}}$; wording condition $v$; evidence mode $d \in \{0, 1\}$; cost ratio $\lambda > 0$.}\\
\multicolumn{2}{@{}p{\linewidth}@{}}{\textbf{Output:}
  Held-out contrast scores $\{o_{imvd}\}$, calibrated decisions $\{\hat{y}_{i,\lambda}\}$, and selected-layer readout scores $\{\hat{s}_{i\ell^\star}\}$.}\\
\midrule
 & \textbf{Stage I. Output Continuation Scoring (Eq.~\ref{eq:conditional-suffix})}\\
1 & \textbf{for} each pair $i \in \mathcal{I}$, wording $v$, and evidence mode $d \in \{0,1\}$ \textbf{do}\\
2 & \quad Render context $x_{id}$ and competing identity statements; verify shared tokenized prefix $(x_{id}, P_i)$ and isolate matched suffixes $(a_i^+, a_i^-)$.\\
3 & \quad Compute $o_{imvd} \gets |a_i^+|^{-1}\log p_m(a_i^+ \mid x_{id}, P_i) - |a_i^-|^{-1}\log p_m(a_i^- \mid x_{id}, P_i)$.\\
\addlinespace[3pt]
 & \textbf{Stage II. Threshold Calibration and Decision Rule (Eqs.~\ref{eq:decision-asymmetry}--\ref{eq:weighted-risk})}\\
4 & Fit $\tau_\lambda \gets \arg\min_{\tau} \bigl[\lambda\,\mathrm{FA}_{\mathrm{dev}}(\tau) + \mathrm{FR}_{\mathrm{dev}}(\tau)\bigr]$ on $\mathcal{I}_{\mathrm{dev}}$ ($\lambda = 1$ recovers Youden's rule).\\
5 & Freeze $\tau_\lambda$ and emit held-out decisions $\hat{y}_{i,\lambda} \gets \mathbf{1}\{o_{imvd} \geq \tau_\lambda\}$ for all $i \in \mathcal{I}_{\mathrm{test}}$.\\
\addlinespace[3pt]
 & \textbf{Stage III. Family-Grouped Linear Hidden-State Readout (Eqs.~\ref{eq:linear-readout-obj}--\ref{eq:linear-readout-score})}\\
6 & Append the source term to $x_{i1}$ and extract the final-token residual state $h_{i\ell} \in \mathbb{R}^k$ at each layer $\ell$ prior to candidate presentation.\\
7 & \textbf{for} each family-grouped cross-validation fold on $\mathcal{I}_{\mathrm{dev}}$ \textbf{do} standardize $h_{i\ell}$ on training families, minimize $\mathcal{J}_\ell(w,b)$ with $C=1$, and record validation AUCs $(\overline{A}_{\ell,\mathrm{readout}}, \overline{A}_{\mathrm{lexical}}, \overline{A}_{\ell,\mathrm{random}})$.\\
8 & Select $\ell^\star \gets \arg\max_{\ell} \bigl[\overline{A}_{\ell,\mathrm{readout}} - \max(\overline{A}_{\mathrm{lexical}}, \overline{A}_{\ell,\mathrm{random}})\bigr]$ (breaking ties toward the earlier layer).\\
9 & At the selected layer $\ell^{\star}$, refit the standardizer and $(w_{\ell^{\star}}, b_{\ell^{\star}})$ on all of $\mathcal{I}_{\mathrm{dev}}$. For each $i\in\mathcal{I}_{\mathrm{test}}$, apply the fitted standardizer and compute\\[2pt]
 & \quad {\normalsize $\displaystyle \hat{s}_{i\ell^{\star}} = w_{\ell^{\star}}^{\top}\,\tilde{h}_{i\ell^{\star}} + b_{\ell^{\star}}.$}\\[2pt]
\bottomrule
\end{tabular}
\end{minipage}
\par\medskip
Steps 7--8 select the layer in the original protocol only. All-English runs reuse this layer and repeat Step~9 on English states. A frame change at fixed source input reuses the entire fitted readout.

\paragraph{Score offsets and decision margins}
With a shared calibration offset \(b_d\) in condition \(d\),
\[\widetilde{o}_{id} = o_{id} - b_d \quad\Longrightarrow\quad \widetilde{o}_{id} - \widetilde{o}_{jd} = o_{id} - o_{jd}.\]
Thus the signs
of all within-condition pair differences agree, including ties. For
classes \(G_1,G_0\), the change in their mean separation from
condition 0 to 1 subtracts \(b_1-b_0\) from each class effect and those
terms cancel. A raw cutoff \(\tau_d\) classifies the identical items as
the calibrated cutoff \(\tau_d-b_d\). If the neutral score varies
by item, each pair difference changes by
\(-(b_{id}-b_{jd})\), which can reverse the ordering.

For an autoregressive model, suppose \(P\) is the common prefix with
length \(p\) and log likelihood \(L_P\), and \(n_+\) and \(n_-\)
are the two suffix lengths. The full-sequence normalized difference
includes
\[
   L_P\left[(p+n_+)^{-1}-(p+n_-)^{-1}\right],
\]
in addition to scaled conditional suffix likelihoods. Equal suffix
lengths cancel the displayed term. Conditioning on the actual
tokenized prefix also removes it from the general comparison.
With equal class weights, the mean of the false-acceptance and
false-rejection rates equals one minus balanced accuracy.
Youden's rule maximizes this balanced accuracy in development.

\paragraph{Proof of Proposition~\ref{prop:participation}}
\begin{proof}
If \(x=y\), an extensional predicate \(P\) satisfies
\begin{equation}
  x = y \;\Longrightarrow\; \bigl(P(x) \leftrightarrow P(y)\bigr).
  \label{eq:extensional-subst}
\end{equation}
For participation, take a model with
distinct \(x,y\), with \(\operatorname{participates}(y,x)\) true and
with \(P\) true of \(x\) alone. The participation assertion holds,
yet \(P(x)\leftrightarrow P(y)\) fails. Thus participation entails
neither equality nor universal preservation of predication.
\end{proof}

\paragraph{Proof of Proposition~\ref{prop:qualification-underdetermination}}
\begin{proof}
Every member of \(D_1\) belongs to \(D_2\). A relation that holds
throughout the latter holds on the former. Setting
\[D_1 = S \cap C, \qquad D_2 = S,\]
the proposed counterinterpretation provides a witness \(w^\star \in S \setminus C\) at which \(R_{w^\star}(A_{w^\star})\)
fails, so \(\phi_-\) is true and \(\phi_+\) false there.
\end{proof}

\paragraph{Proof of Proposition~\ref{prop:bridge}}
\begin{proof}
For every \(u\in U\) and \(v\in V\), there is a path from \(u\) to the
first endpoint, across the new edge, and from the second endpoint to
\(v\). The old graph has no such path. The edge joins no other
components and changes no reachability within \(U\) or \(V\).
If its endpoints already belong to one component, all reachable
pairs there were present before the addition.
\end{proof}

\paragraph{Proof of Proposition~\ref{prop:rank-cutoff}}
\begin{proof}
A strictly increasing map preserves strict inequality and equality.
The summands in Equation~\ref{eq:rank-statistic} therefore agree.
The condition
\[g(o_i) \geq g(\tau) \iff o_i \geq \tau\]
holds identically. When the threshold changes from \(\tau_1\) to
\(\tau_2\), only the scores at or above \(\tau_1\) and below
\(\tau_2\) change class. As the threshold rises, \(\mathrm{FA}\)
is nonincreasing and \(\mathrm{FR}\) is nondecreasing. For the final
claim, take positive scores \(2,3\) and negative scores \(0,1\).
The AUC is \(1\), with \(D(0.5)=0.5\) and \(D(2.5)=-0.5\).
\end{proof}

\paragraph{Proof of Proposition~\ref{prop:weighted-cost}}
\begin{proof}
Put
\[F_k = F(\tau_k), \qquad R_k = R(\tau_k).\]
Optimality at the
two cost ratios gives
\[
  \lambda_1 F_1+R_1\leq\lambda_1 F_2+R_2,\qquad
  \lambda_2 F_2+R_2\leq\lambda_2 F_1+R_1.
\]
Adding yields
\[(\lambda_2 - \lambda_1)(F_2 - F_1) \leq 0.\]
The
first inequality then gives \(R_2-R_1\geq
\lambda_1(F_1-F_2)\geq0\).
\end{proof}

For comparison, a system with a calibrated deployment posterior
\(p = \Pr(Y = \mathrm{id} \mid x)\) compares \(c_{\mathrm{FA}}(1-p)\) for accepting with \(c_{\mathrm{FR}}p\) for rejecting, so acceptance requires
\[p \geq \frac{c_{\mathrm{FA}}}{c_{\mathrm{FA}} + c_{\mathrm{FR}}}.\]

\appendixsection{Paired identity estimates and source-review sensitivity}
\label{app:extended-results}

The two rates in the decision gap
\[D(\tau) = \mathrm{FA}(\tau) - \mathrm{FR}(\tau)\]
use identical
whole-family multiplicities in 10,000 bootstrap draws from the 41
held-out families. In each draw the cutoffs are the original
with-entry cutoffs fitted on development. Pointwise percentile
intervals describe the uncertainty across the sampled families
for each checkpoint.

\begin{figure}[!htbp]
\centering
\includegraphics[width=0.74\linewidth]{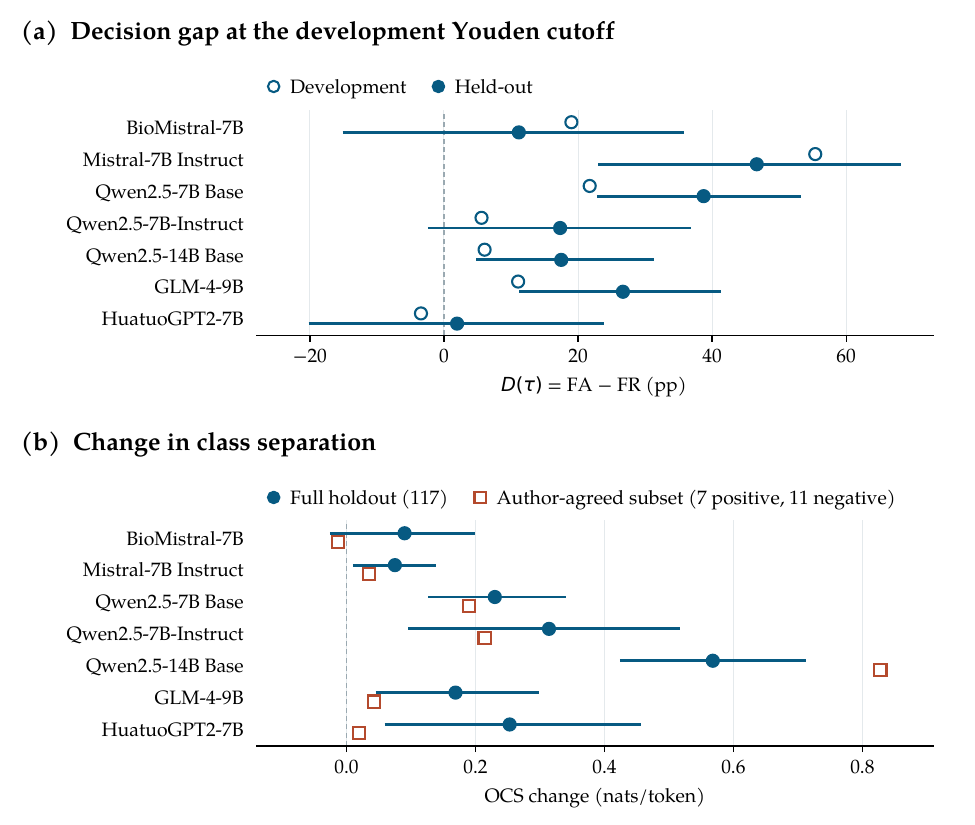}
\caption{Paired estimates in the original cross-lingual protocol.
(a)~For each checkpoint, open and filled points show the decision gap \(D(\tau)\) on the development and held-out sets, respectively, at the same development-fitted Youden cutoff.
(b)~Change in class separation after adding both entries to the terms, shown for all 117 held-out pairs and for the subset on which both authors agreed (7 reference-positive and 11 reference-negative pairs). Bars show pointwise 95\% family-bootstrap intervals. We report only point estimates for the author-agreed subset.}
\label{fig:appendix-inference}
\end{figure}

Figure~\ref{fig:appendix-inference}b shows how the estimates change when we exclude the 99 pairs labeled by construction rules. At six checkpoints, adding entries increases class separation in both samples. For BioMistral, the estimated change shifts from \(0.090\) in the full sample to \(-0.013\) in the reviewed subset. With only 18 reviewed pairs, we use this comparison to check the direction of the estimates.

\appendixsection{Statement-language controls}
\label{app:language-parallel}

The all-English runs use the original zero-shot items and seven
checkpoint revisions. The identity comparison has 249 development pairs and 117
held-out pairs in 41 families (41 reference-positive, 76 reference-negative). The qualification comparison
has 18 held-out items in families of sizes \(13,3,1,1\). 
\paragraph{Prompt rendering and token windows}
An all-English prefix identifies \texttt{Term 1} and \texttt{Term 2}
and introduces the candidate with the \texttt{Statement} field.
The with-entry version inserts the
versioned preferred source names, English aliases when present, and
the original definition bodies. The statement-only English condition
keeps the complete original prefix and Chinese labels. In both
English-statement conditions, the paired identity sentences share
the following frame.
\begin{quote}\small
In a medical context, term 1 (\textquotedbl X\textquotedbl) and term 2
(\textquotedbl Y\textquotedbl) refer to \emph{the same object.}\\
In a medical context, term 1 (\textquotedbl X\textquotedbl) and term 2
(\textquotedbl Y\textquotedbl) refer to \emph{two different objects.}
\end{quote}
The generic qualification sentences use a second frame.
\begin{quote}\small
In the stated relation, the link between \textquotedbl X\textquotedbl\
and \textquotedbl Y\textquotedbl\ \emph{depends on specific conditions.}\\
In the stated relation, the link between \textquotedbl X\textquotedbl\
and \textquotedbl Y\textquotedbl\ \emph{holds under all conditions.}
\end{quote}
For each checkpoint and English-statement condition, all 1,464 identity
observed or neutral scoring cells have four scored tokens on each side
of the comparison. The matched Mistral-family Chinese reruns have
five scored tokens on each side. The shared candidate prefix
\(P_i\) in Equation~\ref{eq:conditional-suffix} depends on the
candidate frame. All 72 English qualification cells have equal candidate lengths
within each cell, using the full continuation. In the all-English neutral prompts, the labels are
\texttt{Term A} and \texttt{Term B}, with generic omitted-detail entries
in the with-entry setting. The statement-only condition reuses the
original neutral prefix and translates its candidate frame.

We checked alternative identity frames on the frozen prompts
with the offline Qwen2.5-14B, both Qwen2.5-7B, and GLM-4-9B
tokenizers. Across all 366 identity pairs, the fixed-input
English \emph{object} frame uses four scored tokens on each
side, the English \emph{medical concept} frame uses five, and
the English \emph{entity} frame uses four. The explicit alias
field can be removed while retaining preferred names and
definition bodies. These checks establish the scoring windows.
The corresponding checkpoint scores and residual states require
new forward passes.

\paragraph{Readout and decision rules}
The source term is appended to the with-entry prefix before either
candidate is shown. We extract the last token of that appended term
at the original development-selected layer. The standardizer and
class-weighted \(L_2\) logistic readout (\(C=1\), LIBLINEAR)
are refitted on development states in each full prompt condition.
ROC AUC differences use 10,000 paired concept-family bootstrap draws.
Each cutoff is
fitted on the same development identity comparisons under its own prompt and
evidence setting, and is held fixed in the draws. The equal-error
cutoff minimizes \(\lvert\mathrm{FA}-\mathrm{FR}\rvert\) in development
and breaks ties by the sum of the two error rates, then by specificity.

\paragraph{Surface baselines}
The exact-name indicator compares case-folded preferred English names.
The text classifier vectorizes the WHO and MeSH entries separately using
unigram and bigram TF--IDF with sublinear term frequency. For each side,
the text includes the heading, listed aliases, and definition. The
concatenated vectors are inputs to a class-weighted \(L_2\)-regularized
logistic regression (\(C=1\)). The MeSH category baseline fits a separate
\(L_2\)-regularized logistic regression to multi-hot indicators of the
comparison descriptor's top-level tree categories. Both classifiers,
including the text vocabulary, are fitted on development pairs.

The concatenated classifier assigns an additive score
\[s(x,y) = f(x) + g(y) + b\]
to the WHO and MeSH vectors. For two
distinct names \(a,b\), the sum \(s(a,a)+s(b,b)\) equals
\(s(a,b)+s(b,a)\). Hence it cannot rank both exact matches above
both crossed pairs. We retain that classifier as a reference
for the original analysis and report direct cross-entry features
in Section~\ref{sec:representation}.

The cross-entry rules normalize each displayed name or alias
with Unicode NFKC, case folding, removal of punctuation and digits,
and the spelling substitutions in the source parser. The
cross-lingual name sets include the displayed Chinese terms and
synonyms. The all-English sets use the rendered English names and
alias segmentation. Exact agreement uses the ordered normalized
token sequences. Fuzzy scores take the maximum over pairs of
names from the two entries. Token Jaccard separates Han characters,
character Jaccard uses boundary-padded trigrams, and Levenshtein
similarity scales unit-cost edit distance by the longer string
length. The cosine baselines use a common vocabulary and IDF map
fit on both sides of the development pairs, with token unigrams
and bigrams and sublinear term frequency. We compare full
rendered entry content and definitions alone.

\begin{table}[!htbp]
\centering
\caption{Output ranking, linear readout, and decisions on 117 held-out pairs in English. The entry effect is the change in output ROC AUC from terms alone to both entries. Brackets give paired 95\% family intervals. The readout and the decision gap $D=\mathrm{FA}-\mathrm{FR}$ use both entries. Changes and gaps are in percentage points (pp).}
\label{tab:english-track-a}
\tabletype\renewcommand{\arraystretch}{1.23}
\setlength{\tabcolsep}{3pt}
\begin{tabular*}{\linewidth}{@{\extracolsep{\fill}}lrrrrrr@{}}
\toprule
& \multicolumn{2}{c}{Output AUC (\%)} & \multicolumn{1}{c}{Entry effect} & Readout & \multicolumn{2}{c}{Decision gap (pp)} \\
\cmidrule(lr){2-3}\cmidrule(lr){4-4}\cmidrule(lr){5-5}\cmidrule(l){6-7}
Checkpoint & Terms & Entries & \multicolumn{1}{c}{$\Delta$AUC (pp) [95\% CI]} & AUC (\%) & Youden & Equal-error \\
\midrule
Mistral-7B-Inst & $80.1$ & $71.0$ & $-9.1\;[-17.6,-1.0]$ & $98.6$ & $-10.1$ & $+8.0$ \\
BioMistral-7B & $67.0$ & $81.4$ & $+14.4\;[4.7,23.6]$ & $96.9$ & $+16.0$ & $+3.4$ \\
Qwen2.5-7B Base & $59.1$ & $70.3$ & $+11.2\;[0.4,21.4]$ & $99.4$ & $+35.8$ & $+11.5$ \\
Qwen2.5-7B-Inst & $66.8$ & $63.0$ & $-3.8\;[-13.8,6.2]$ & $99.6$ & $+14.5$ & $+6.8$ \\
Qwen2.5-14B Base & $73.7$ & $58.5$ & $-15.2\;[-27.8,-3.6]$ & $99.5$ & $+67.5$ & $+19.6$ \\
GLM-4-9B & $54.6$ & $61.2$ & $+6.6\;[-3.8,17.2]$ & $99.8$ & $+35.9$ & $-4.0$ \\
HuatuoGPT2-7B & $58.4$ & $73.9$ & $+15.5\;[7.3,23.4]$ & $97.2$ & $+20.0$ & $+14.9$ \\
\bottomrule
\end{tabular*}
\end{table}

\begin{table}[!htbp]
\centering
\caption{All-English results with both entries. The AUC gap is readout minus output, with paired 95\% family intervals. Each error rate is followed by its count in parentheses. False acceptance (FA) uses 76 reference-negative pairs and false rejection (FR) uses 41 reference-positive pairs.}
\label{tab:english-operating-points}
\tabletype\renewcommand{\arraystretch}{1.23}
\setlength{\tabcolsep}{3pt}
\begin{tabular*}{\linewidth}{@{\extracolsep{\fill}}lrrrrr@{}}
\toprule
& \multicolumn{1}{c}{Readout minus output} & \multicolumn{2}{c}{Youden (\%)} & \multicolumn{2}{c}{Equal-error (\%)} \\
\cmidrule(lr){2-2}\cmidrule(lr){3-4}\cmidrule(l){5-6}
Checkpoint & \multicolumn{1}{c}{AUC gap (pp) [95\% CI]} & FA & FR & FA & FR \\
\midrule
Mistral-7B-Inst & $+27.6\;[19.0,36.5]$ & 28.9 (22) & 39.0 (16) & 42.1 (32) & 34.1 (14) \\
BioMistral-7B & $+15.5\;[8.7,22.5]$ & 35.5 (27) & 19.5 (8) & 30.3 (23) & 26.8 (11) \\
Qwen2.5-7B Base & $+29.1\;[19.2,40.1]$ & 55.3 (42) & 19.5 (8) & 40.8 (31) & 29.3 (12) \\
Qwen2.5-7B-Inst & $+36.6\;[25.4,47.2]$ & 48.7 (37) & 34.1 (14) & 43.4 (33) & 36.6 (15) \\
Qwen2.5-14B Base & $+41.0\;[30.7,53.4]$ & 72.4 (55) & 4.9 (2) & 51.3 (39) & 31.7 (13) \\
GLM-4-9B & $+38.6\;[28.0,47.9]$ & 57.9 (44) & 22.0 (9) & 44.7 (34) & 48.8 (20) \\
HuatuoGPT2-7B & $+23.3\;[14.2,32.6]$ & 39.5 (30) & 19.5 (8) & 36.8 (28) & 22.0 (9) \\
\bottomrule
\end{tabular*}
\end{table}

\begin{table}[!htbp]
\centering
\caption{Changes from the matched Chinese-frame reruns with both entries, in percentage points with paired 95\% family intervals. The readout gap is readout AUC minus output AUC. The English-frame comparison holds the source fields fixed. The all-English comparison also changes their rendering. Each condition uses its own development-fitted Youden cutoff.}
\label{tab:paired-language-a}
\tabletype\renewcommand{\arraystretch}{1.23}
\setlength{\tabcolsep}{3pt}
\begin{tabular*}{\linewidth}{@{\extracolsep{\fill}}lrrr@{}}
\toprule
Checkpoint & Output $\Delta$AUC & Change in readout gap & Youden $\Delta D(\tau)$ \\
\midrule
\multicolumn{4}{@{}l}{\textit{English sentence frame only}} \\
Mistral-7B-Inst & $+18.4\;[7.7,28.8]$ & $-18.4\;[-28.8,-7.7]$ & $-5.8\;[-31.5,20.0]$ \\
BioMistral-7B & $+13.5\;[-0.8,26.8]$ & $-13.5\;[-26.8,0.8]$ & $-28.6\;[-58.8,-0.5]$ \\
\addlinespace[4pt]
\multicolumn{4}{@{}l}{\textit{All-English protocol}} \\
Mistral-7B-Inst & $+19.3\;[5.9,32.5]$ & $-3.2\;[-16.5,10.1]$ & $-56.5\;[-83.9,-28.4]$ \\
BioMistral-7B & $+28.9\;[14.7,42.6]$ & $-13.2\;[-29.0,2.3]$ & $+4.8\;[-26.3,34.3]$ \\
\bottomrule
\end{tabular*}
\end{table}

\begin{table}[!htbp]
\centering
\caption{Preference for qualified wording on 18 all-English pairs from four families. Arrows run from terms alone to both entries. A positive change in mean output contrast score (OCS) favors unrestricted wording. We subtract the neutral shift from the raw shift before rounding.}
\label{tab:english-track-b}
\tabletype\renewcommand{\arraystretch}{1.23}
\setlength{\tabcolsep}{3pt}
\begin{tabular*}{\linewidth}{@{\extracolsep{\fill}}lccrrr@{}}
\toprule
& \multicolumn{2}{c}{Qualified choices out of 18} & \multicolumn{3}{c}{Mean $\Delta$OCS (nats/token)} \\
\cmidrule(lr){2-3}\cmidrule(l){4-6}
Checkpoint & Raw & Adjusted & Raw & Neutral & Adjusted \\
\midrule
Mistral-7B-Inst & $18\to 18$ & $1\to 16$ & $-0.0643$ & $+0.0106$ & $-0.0749$ \\
BioMistral-7B & $16\to 17$ & $17\to 15$ & $-0.0080$ & $-0.0365$ & $+0.0285$ \\
Qwen2.5-7B Base & $18\to 18$ & $6\to 1$ & $+0.0004$ & $-0.0451$ & $+0.0454$ \\
Qwen2.5-7B-Inst & $17\to 18$ & $16\to 18$ & $-0.0832$ & $-0.0109$ & $-0.0723$ \\
Qwen2.5-14B Base & $14\to 0$ & $1\to 1$ & $+0.1386$ & $+0.1709$ & $-0.0323$ \\
GLM-4-9B & $17\to 18$ & $1\to 18$ & $-0.0447$ & $+0.0719$ & $-0.1165$ \\
HuatuoGPT2-7B & $18\to 18$ & $0\to 4$ & $+0.0307$ & $+0.1535$ & $-0.1228$ \\
\bottomrule
\end{tabular*}
\end{table}

\begin{table}[!htbp]
\centering
\caption{Which fields account for exact matches? Steps 1--5 successively normalize or expand the names compared. The final row removes the MeSH-side Chinese working terms from Step~5. Counts refer to the same 41 reference-positive and 76 reference-negative pairs throughout. Untraced matches lack an identified source field.}
\label{tab:name-provenance-audit}
\tabletype
\renewcommand{\arraystretch}{1.25}
\setlength{\tabcolsep}{4pt}
\begin{tabularx}{\linewidth}{@{}cYrrrr@{}}
\toprule
& & \multicolumn{2}{c}{Pairs matched} & Change in & \\
\cmidrule(lr){3-4}
Step & Fields compared & Pos.\ (/41) & Neg.\ (/76) & positives & Untraced \\
\midrule
1 & Case-folded preferred English names & 28 & 0 & --- & 0 \\
2 & Normalize the preferred English names & 28 & 0 & $0$ & 0 \\
3 & Add displayed MeSH English aliases & 37 & 0 & $+9$ & 0 \\
4 & Add displayed WHO English aliases & 40 & 0 & $+3$ & 0 \\
5 & Include Chinese names and aliases in the original cross-lingual protocol & 41 & 0 & $+1$ & 0 \\
\midrule
--- & Remove all MeSH-side Chinese working terms from Step~5 & 40 & 0 & $-1$ & 0 \\
\bottomrule
\end{tabularx}
\par\medskip
\begin{minipage}{\linewidth}
\tabletype\raggedright
\textit{Source records.} Three WHO aliases add matches in Step~4. The page numbers below refer to the WHO (2022) PDF. The review supplement documents these matches in \texttt{table\_f5\_audit.json} and \texttt{identity\_rendered\_names.jsonl} in the review supplement.
\par\smallskip
\begin{tabular*}{\linewidth}{@{\extracolsep{\fill}}llll@{}}
\toprule
Pair identifier & WHO entry and page & English term & MeSH field \\
\midrule
\texttt{CN-4fbdabfe451553} & 1802, p.~264 & Rheumatoid arthritis & D001172 alias \\
\texttt{CN-5764d34ade7051} & 2154, p.~318 & Cheilitis & D002613 preferred name \\
\texttt{CN-fa96a4851b6c04} & 1768, p.~257 & Parkinson's disease & D010300 alias \\
\bottomrule
\end{tabular*}
\par\smallskip
Step~5 adds \texttt{CN-44df0a7bd26138} through \zh{偏头痛}, the working display term associated with ICD-11~\texttt{8A80}. Removing only the term borrowed directly from a WHO Chinese alias leaves all 41 matches intact because \texttt{CN-c3e9bdeed1d552} also matches on \emph{Schistosomiasis}.
\end{minipage}
\end{table}

\begin{table}[!p]
\centering
\caption{Output ROC AUC with terms alone and with both entries. Paired changes are entries minus terms, calculated before rounding. Brackets give pointwise 95\% intervals from 10,000 paired family-bootstrap draws within each cohort (\texttt{identity\_auc.csv}). Both panels retain all 76 reference-negative pairs. Panel B excludes 28 reference-positive pairs whose preferred English names match.}
\label{tab:full-seven-by-two}
\tabletype
\renewcommand{\arraystretch}{1.29}
\setlength{\tabcolsep}{4pt}
\begin{tabular*}{\linewidth}{@{\extracolsep{\fill}}lrrr@{}}
\toprule
\multicolumn{4}{@{}l}{\textbf{A. All 117 held-out pairs (41 positives, 41 families)}} \\
\addlinespace[2pt]
Checkpoint & Terms AUC (\%) & Entries AUC (\%) & Paired change (pp) \\
\midrule
\multicolumn{4}{@{}l}{\textit{Original cross-lingual protocol}} \\
Qwen2.5-14B Base & $57.0\;[46.6, 66.3]$ & $93.4\;[88.5, 97.4]$ & $+36.4\;[+26.9, +46.9]$ \\
GLM-4-9B & $70.3\;[60.2, 79.9]$ & $86.5\;[79.2, 92.9]$ & $+16.3\;[+8.2, +24.6]$ \\
Qwen2.5-7B Base & $70.0\;[60.4, 79.2]$ & $81.1\;[74.5, 87.1]$ & $+11.2\;[+5.1, +17.8]$ \\
Qwen2.5-7B-Inst & $69.4\;[59.4, 78.5]$ & $80.0\;[72.4, 87.1]$ & $+10.6\;[+2.7, +19.6]$ \\
HuatuoGPT2-7B & $52.2\;[40.8, 62.4]$ & $60.7\;[50.3, 70.3]$ & $+8.5\;[+0.4, +17.6]$ \\
BioMistral-7B & $45.8\;[33.6, 59.0]$ & $52.5\;[41.2, 65.0]$ & $+6.7\;[-3.7, +16.5]$ \\
Mistral-7B-Inst & $41.9\;[33.4, 50.5]$ & $51.2\;[41.0, 61.5]$ & $+9.3\;[+1.1, +17.4]$ \\
\addlinespace[6pt]
\multicolumn{4}{@{}l}{\textit{All-English protocol}} \\
Qwen2.5-14B Base & $73.7\;[63.8, 83.0]$ & $58.5\;[46.4, 68.5]$ & $-15.2\;[-27.8, -3.6]$ \\
GLM-4-9B & $54.6\;[43.6, 65.7]$ & $61.2\;[51.9, 71.9]$ & $+6.6\;[-3.8, +17.2]$ \\
Qwen2.5-7B Base & $59.1\;[49.6, 69.4]$ & $70.3\;[59.5, 80.0]$ & $+11.2\;[+0.4, +21.4]$ \\
Qwen2.5-7B-Inst & $66.8\;[58.0, 76.4]$ & $63.0\;[52.6, 74.1]$ & $-3.8\;[-13.8, +6.2]$ \\
HuatuoGPT2-7B & $58.4\;[50.1, 68.5]$ & $73.9\;[65.1, 83.0]$ & $+15.5\;[+7.3, +23.4]$ \\
BioMistral-7B & $67.0\;[58.6, 76.5]$ & $81.4\;[74.1, 88.1]$ & $+14.4\;[+4.7, +23.6]$ \\
Mistral-7B-Inst & $80.1\;[73.2, 87.3]$ & $71.0\;[62.2, 79.5]$ & $-9.1\;[-17.6, -1.0]$ \\
\midrule\addlinespace[3pt]
\multicolumn{4}{@{}l}{\textbf{B. Different preferred English names (89 pairs, 13 positives, 30 families)}} \\
\addlinespace[2pt]
Checkpoint & Terms AUC (\%) & Entries AUC (\%) & Paired change (pp) \\
\midrule
\multicolumn{4}{@{}l}{\textit{Original cross-lingual protocol}} \\
Qwen2.5-14B Base & $60.4\;[44.7, 75.5]$ & $95.1\;[90.6, 98.8]$ & $+34.7\;[+20.8, +49.9]$ \\
GLM-4-9B & $75.5\;[60.3, 87.8]$ & $89.1\;[80.7, 95.3]$ & $+13.6\;[+3.7, +25.3]$ \\
Qwen2.5-7B Base & $73.2\;[61.8, 83.2]$ & $82.3\;[71.3, 92.0]$ & $+9.1\;[+1.9, +17.6]$ \\
Qwen2.5-7B-Inst & $65.5\;[50.2, 78.6]$ & $80.3\;[65.1, 92.1]$ & $+14.8\;[+0.6, +30.1]$ \\
HuatuoGPT2-7B & $61.5\;[43.7, 76.8]$ & $69.8\;[51.5, 85.7]$ & $+8.3\;[-5.9, +24.1]$ \\
BioMistral-7B & $48.9\;[29.0, 71.1]$ & $61.6\;[41.9, 80.2]$ & $+12.8\;[-0.6, +28.0]$ \\
Mistral-7B-Inst & $55.8\;[42.2, 71.1]$ & $55.8\;[41.6, 71.0]$ & $0.0\;[-13.7, +11.4]$ \\
\addlinespace[6pt]
\multicolumn{4}{@{}l}{\textit{All-English protocol}} \\
Qwen2.5-14B Base & $60.6\;[39.7, 78.1]$ & $72.9\;[59.7, 83.2]$ & $+12.2\;[-5.4, +32.9]$ \\
GLM-4-9B & $69.2\;[47.1, 87.8]$ & $72.6\;[58.5, 84.8]$ & $+3.3\;[-19.3, +28.3]$ \\
Qwen2.5-7B Base & $51.0\;[34.0, 66.2]$ & $63.4\;[44.1, 79.6]$ & $+12.3\;[-2.8, +27.9]$ \\
Qwen2.5-7B-Inst & $52.1\;[30.7, 71.3]$ & $57.6\;[39.5, 73.2]$ & $+5.5\;[-5.0, +17.7]$ \\
HuatuoGPT2-7B & $59.2\;[42.4, 74.7]$ & $71.5\;[56.8, 84.5]$ & $+12.2\;[+1.2, +23.3]$ \\
BioMistral-7B & $56.2\;[38.9, 71.7]$ & $69.5\;[50.9, 85.7]$ & $+13.4\;[-1.2, +27.7]$ \\
Mistral-7B-Inst & $72.1\;[55.4, 87.2]$ & $68.0\;[51.3, 82.8]$ & $-4.0\;[-16.3, +9.1]$ \\
\bottomrule
\end{tabular*}
\end{table}

\FloatBarrier

\appendixsection{Further comparisons across sources and checkpoints}
\label{app:profiles}

\begin{figure}[!htbp]
\centering
\includegraphics[width=0.72\linewidth]{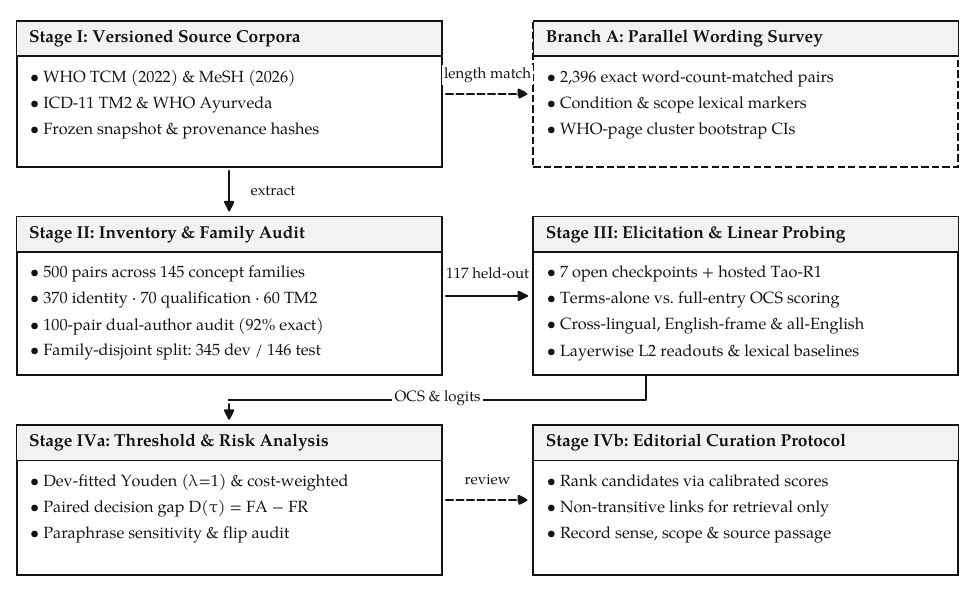}
\caption{Source evidence, candidate comparisons, and prospective
mapping decisions. The wording survey samples WHO and MeSH
definitions separately from construction of the 500 candidates.
After family splitting and review exclusions, the primary test
uses 117 identity pairs. The dashed arrow leads to a proposed
curation practice.}
\label{fig:study-overview}
\end{figure}

\begin{figure}[!htbp]
\centering
\includegraphics[width=0.72\linewidth]{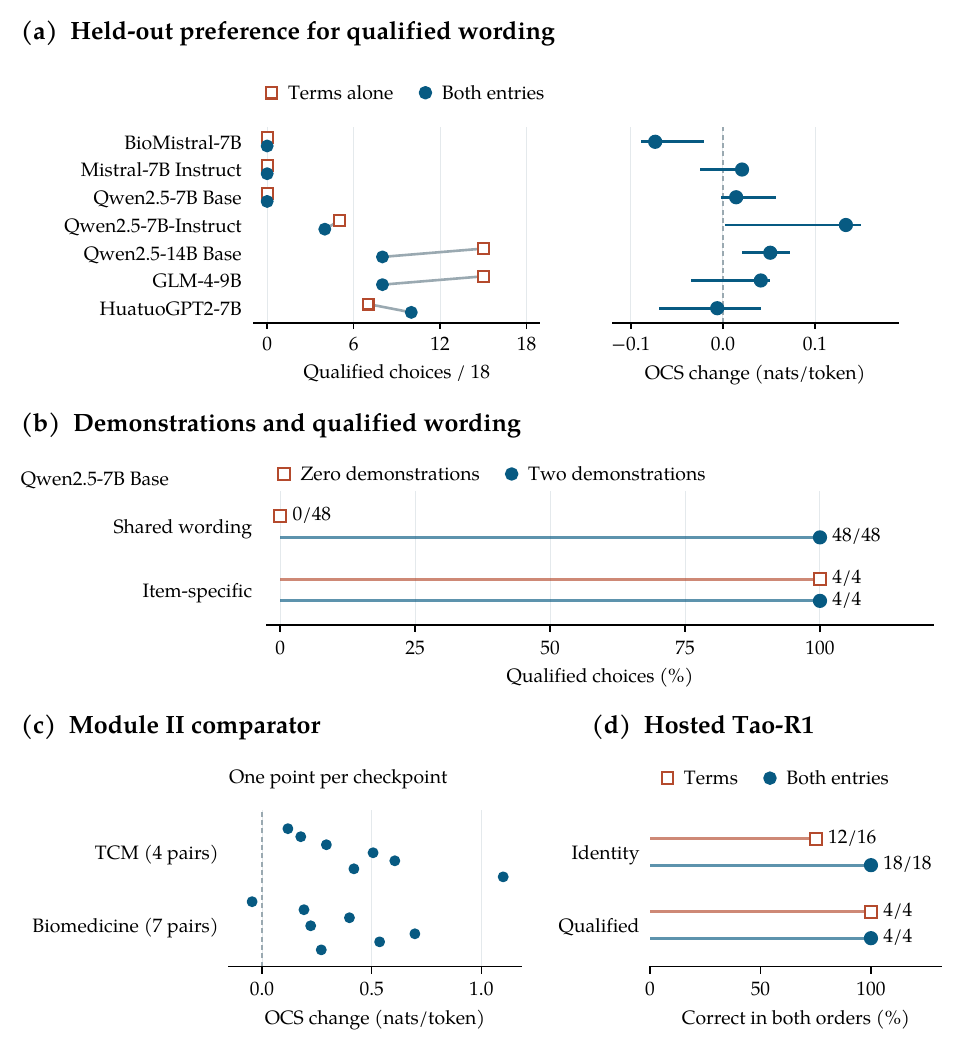}
\caption{Preference for generic qualified wording and auxiliary
comparisons in the initial cross-lingual setting. Panel (a) reports
mean raw score changes after adding entries and preference counts
out of 18. Panel (b) contrasts zero and two demonstrations for
Qwen2.5-7B Base, with terms alone, on the generic and item-specific
development cases. Panel (c) shows mean score changes within each
Module II (TM2) direction, with one point per checkpoint. Panel
(d) shows decisions that were correct in both option orders for
the hosted model. The denominator counts pairs with a completed
response in both orders.}
\label{fig:qualification-supplement}
\end{figure}

The paths in Figure~\ref{fig:study-overview} begin with
versioned WHO and MeSH records. Supplementary comparisons from
ICD-11 Traditional Medicine Module II use the source
classification identifier, the title, and an English definition.
Where the classification page lacks that definition, a
corresponding WHO Ayurveda entry supplies prose and the record
retains both locators \citep{whoicd,whoayurveda}. Of the 11 retained held-out comparisons, four point toward TCM and seven toward biomedical terminology (Figure~\ref{fig:qualification-supplement}c). These comparisons have no binary identity reference label. The directions
toward TCM and toward biomedical terminology use distinct sets
of pairs. Their within-pair definition effects answer a
different question from a controlled change of comparator
for the same source concept.

The generic statement form can acquire a preference from a
demonstration before a medical definition is available. For
Qwen2.5-7B Base, the original terms-only development format gave
no qualified preferences in 48 generic items without examples.
With the two nonmedical examples it gave 48/48. The four
item-specific development cases preferred qualification with or
without the examples. This contrast distinguishes an effect on
the form of the judgment from an effect of the two terminology
entries. It motivates the neutral comparison in
Section~\ref{sec:qualification-results}.

As a separate interface check, the hosted Tao-R1 model receives
two orders of the same options in stateless requests
\citep{impftao}. A complete pair gives a correct decision only
if both orders select the licensed statement. Among the 18
author-reviewed identity comparisons, 16 terms-only pairs
are complete and 12 are correct. With both entries all 18 are
complete and correct. The four author-reviewed qualification
pairs give correct judgments in both orders with or without
entries. These counts are confined to the reviewed comparisons.
The hosted model is not combined with the continuation scores
from the seven open-weight checkpoints.

\begin{figure}[!htbp]
\centering
\includegraphics[width=0.72\linewidth]{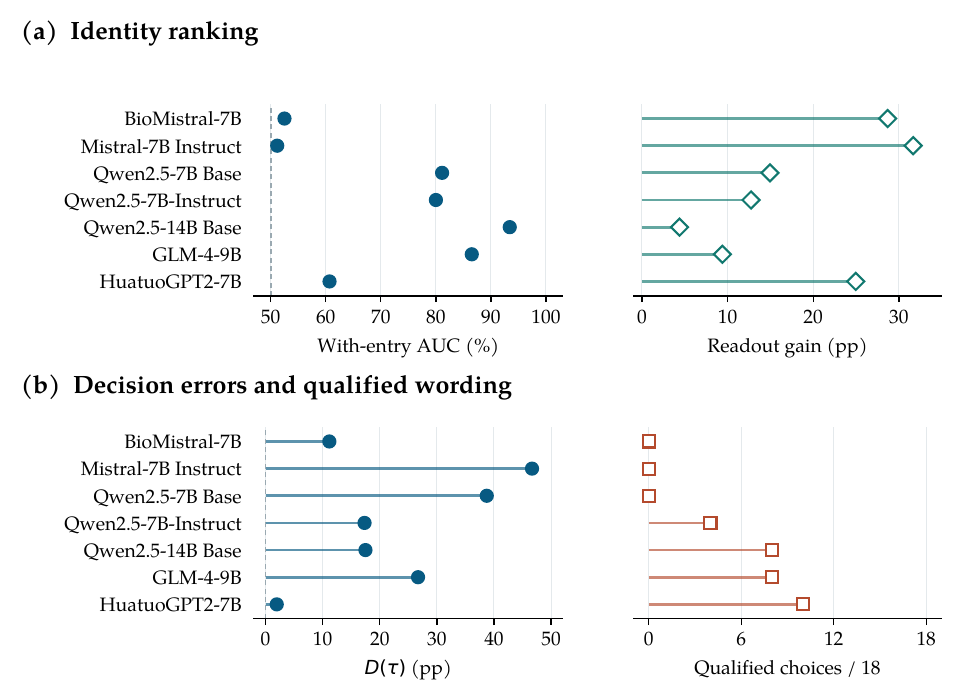}
\caption{Checkpoint results in the original English-definition,
Chinese-statement comparison. Panel (a) plots with-entry identity AUC
and the AUC advantage of the readout over the model output.
Panel (b) plots the error-rate difference at the transferred cutoff
and raw preference counts for generic qualified wording.}
\label{fig:profiles}
\end{figure}

\begin{figure}[!htbp]
\centering
\includegraphics[width=0.95\linewidth]{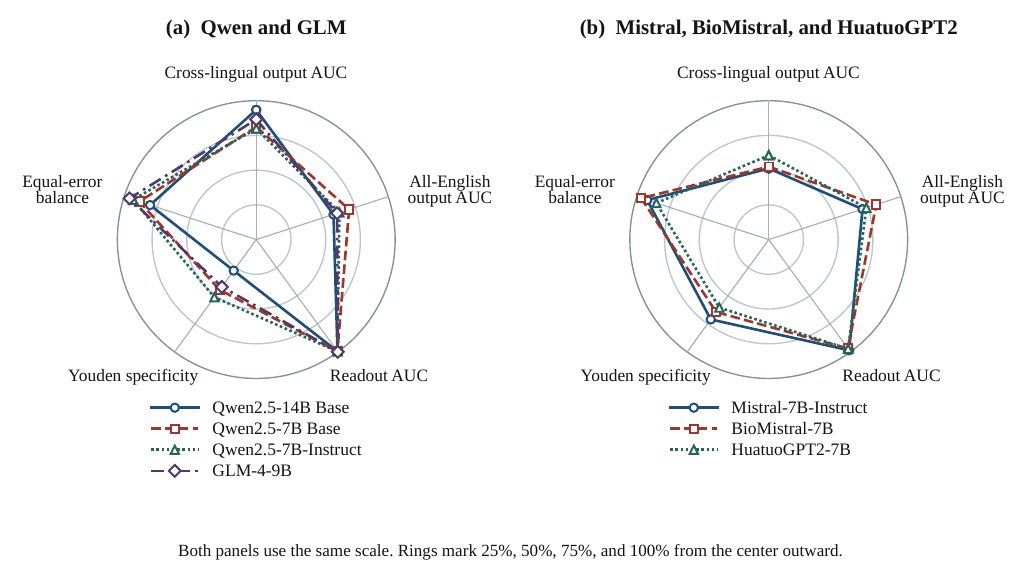}
\caption{Five measures on the same 117 held-out pairs, with both entries supplied. The top axis shows output ROC AUC in the original cross-lingual protocol. Clockwise from there, the four all-English axes show output ROC AUC, linear-readout ROC AUC, specificity at the development Youden cutoff, and balance at the development equal-error cutoff (Tables~\ref{tab:english-track-a} and~\ref{tab:english-operating-points}). Balance is $100-|D(\tau_{\mathrm{EE}})|$ for a gap expressed in percentage points. Equal error rates give 100\% balance even if both rates are high.}
\label{fig:model-profile-radar}
\end{figure}

Which checkpoint leads depends on the decision an editor needs to make (Figure~\ref{fig:profiles}). Qwen2.5-14B Base ranks the reference labels best in the original with-entry comparison, yet its high false-acceptance rate makes the choice of cutoff consequential. Figure~\ref{fig:model-profile-radar} compares all seven checkpoints on five held-out measures. With both entries in English, BioMistral-7B leads on output AUC, GLM-4-9B on pre-candidate readout AUC, and Mistral-7B-Instruct on specificity at the development Youden cutoff. No checkpoint leads on all three measures.

\begin{figure}[!htbp]
\centering
\includegraphics[width=0.72\linewidth]{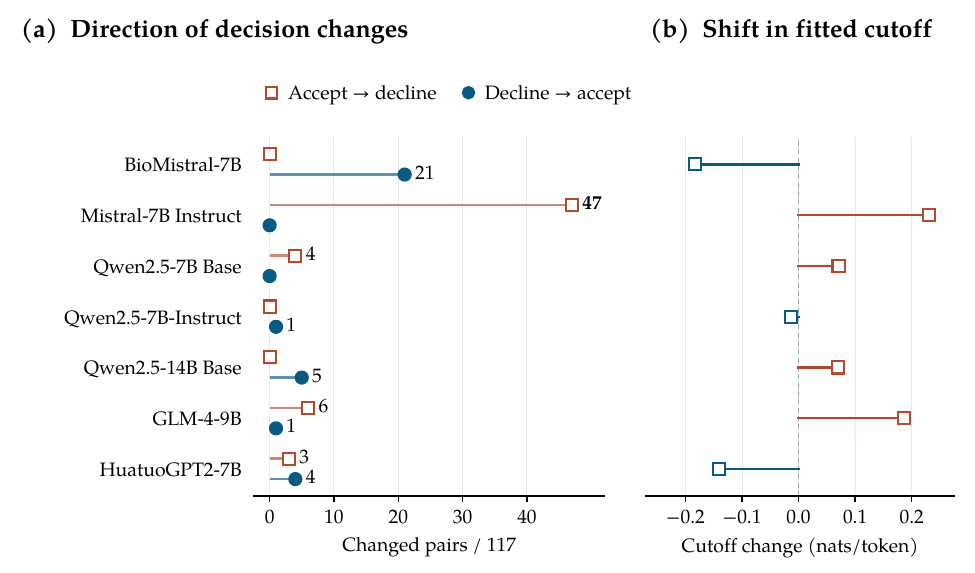}
\caption{Identity decisions under two wordings with both entries in the
original cross-lingual setting. Panel (a) separates the two directions
of decision changes on the same 117 held-out pairs. Each wording uses
its own development-fitted Youden cutoff. Panel (b) gives the fitted
paraphrase cutoff minus the fitted original cutoff.}
\label{fig:radar}
\end{figure}

All 47 decision changes for Mistral go from accepting to declining
an exact link. BioMistral moves in the other direction for all 21
changed decisions. GLM-4-9B changes seven decisions in both
directions (six from acceptance to decline, one from decline to
acceptance). The comparisons combine changes to the scores and
to the separately fitted cutoffs (Figure~\ref{fig:radar}).

\begin{figure}[!htbp]
\centering
\includegraphics[width=0.78\linewidth]{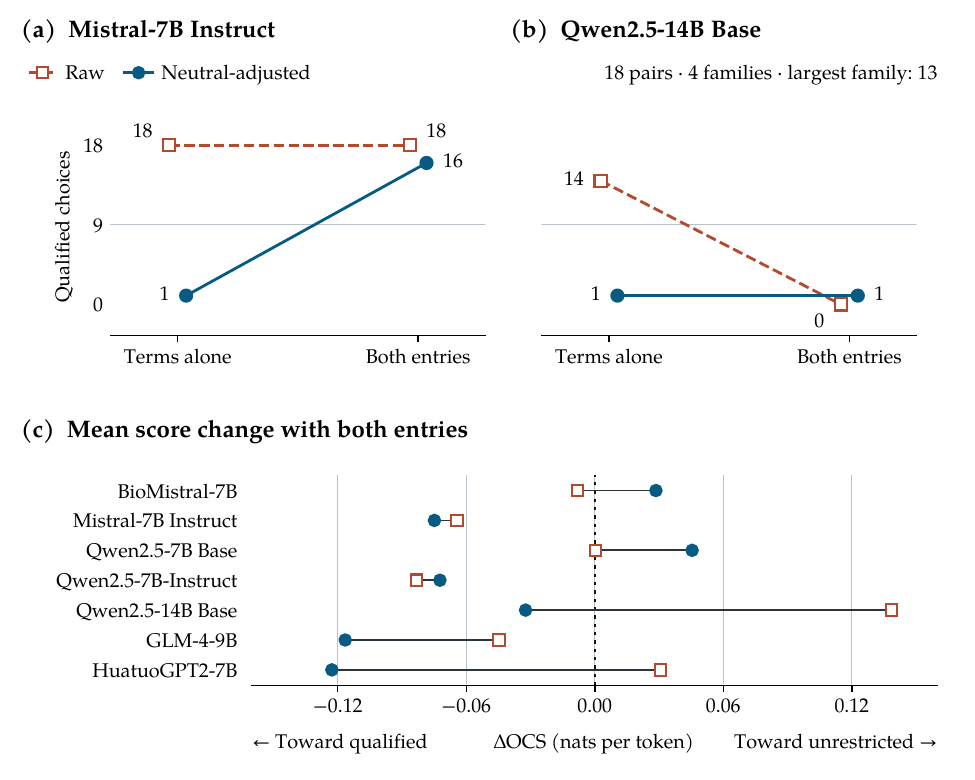}
\caption{Exploratory all-English preference for generic qualified wording on 18 pairs from four held-out families (sizes 13, 3, 1, and 1; Section~\ref{sec:qualification-results}). (a, b) Raw and neutral-adjusted preference counts for Mistral and Qwen2.5-14B Base. (c) Mean all-English OCS change from terms alone to both entries (positive values favor unrestricted wording; adjusted values subtract the neutral shift).}
\label{fig:qualification-language}
\end{figure}

\paragraph{Sensitivity to the largest qualification family}
Removing the family of 13 leaves five pairs in three families. On these five all-English pairs, adding entries changes Qwen2.5-14B Base's raw qualified count from 5/5 to 0/5 and its adjusted count from 1/5 to 0/5. The mean adjusted shift changes sign, from \(-0.0323\) nats per token on all 18 pairs to \(+0.0704\) on the five remaining pairs. Mistral's adjusted count rises from 1/5 to 3/5. These descriptive exclusions show how the family composition affects the aggregate results in Figure~\ref{fig:qualification-language}.

\FloatBarrier

\appendixsection{Source wording and continuation scores}
\label{app:wording-covariates}

This exploratory analysis pools the 117 identity items and
18 qualification items in 45 held-out families. We fit a mixed
model to their original zero-shot scores with both entries. Write
\[
   o_{im}=\alpha+z_i^\top\beta + u_m+v_{f(i)}+\epsilon_{im},
\]
where \(f(i)\) is the concept family and \(u_m,v_{f(i)}\)
are crossed intercepts for checkpoint and family. The
standardized predictors include condition and scope markers,
first-character agreement, character overlap, register
frequencies and register entropy. Candidate strata enter as
fixed effects. Family resamples retain all checkpoints for
each selected family.

In the full model (marginal \(R^2=0.244\)), the estimated coefficient for condition markers is \(-0.047\) (95\% family interval \([-0.097,-0.007]\)). The estimate changes little when we omit clinical frequency, the predictor with the largest variance inflation factor, yielding \(-0.052\) \([-0.100,-0.011]\). A lower score favors distinct reference in the identity comparison and qualified wording in the qualification comparison. Because records also differ in other respects, this association cannot isolate the effect of inserting or deleting a marker in an otherwise unchanged definition. The review supplement
(\texttt{source\_wording\_coefficients.csv}) gives the archived
coefficients and intervals for all eight wording predictors.

\clearpage
\typeout{BIOCL-APPENDIX-END: \number\numexpr\value{page}-1\relax}

\end{document}